\documentclass[10pt,twocolumn,letterpaper]{article}

\usepackage{cvpr}              % To produce the CAMERA-READY version
\usepackage{microtype}

\definecolor{cvprblue}{rgb}{0.21,0.49,0.74}
\usepackage[pagebackref,breaklinks,colorlinks,allcolors=cvprblue]{hyperref}

\def\confName{CVPR}
\def\confYear{2027}

\title{SCoPE: Leveraging \underline{S}earch and \underline{Co}nfirmatory \underline{P}atterns in \underline{E}ye-Gaze\\ Improves Gaze-Guided Medical Image Analysis}
 
\author{
Michael Gl\"ockler$^{1}$ \qquad
Hannah Kniesel$^{1}$ \qquad
Xi Wang$^{1,2,3}$ \qquad
Timo Ropinski$^{1}$\\[2mm]
$^{1}$Ulm University \quad
$^{2}$Technical University of Munich \quad
$^{3}$Munich Center for Machine Learning\\
{\tt\small \{firstname.lastname\}@uni-ulm.de}
}

\usepackage{graphicx}
\usepackage{amsmath}
\usepackage{amssymb}
\usepackage{booktabs}
\usepackage{multirow}
\usepackage{pifont}
\usepackage{makecell}
\begin{document}

% \iffalse
\iftrue 

\maketitle

%%%%%%%%% ABSTRACT
\begin{abstract}

Image-based medical diagnosis involves distinct phases of visual attention, including exploratory search for potential abnormalities and focused inspection of diagnostic evidence. Despite their distinct visual characteristics, existing gaze prediction models do not explicitly distinguish between these phases. We introduce SCoPE, a finding-conditioned gaze predictor that models the distinct spatial characteristics of search and confirmation through phase-aware fixation history and specialized prediction heads, while text-conditioned evidence grounding guides confirmatory fixations toward finding-relevant regions. To enable such phase-aware supervision, we derive the Evidence-Grounded Gaze (EGG) benchmark, which distinguishes exploratory search from evidence confirmation in radiologist scanpaths. SCoPE outperforms existing gaze predictors in scanpath similarity and evidence-region recall. By combining exploratory search with finding-specific evidence confirmation, its predicted scanpaths can provide structured gaze guidance for downstream medical image analysis without requiring recorded eye tracking data on target datasets. Replacing conventional sentence-aligned radiologist gaze with these predictions improves performance across three downstream tasks, raising abnormality localization IoU from 12.04\% to 21.01\%, CT slice prioritization Hit@10 from 51.57\% to 58.19\%, and modestly improving zero-shot classification macro F1 from 56.99\% to 57.63\%. Project page: \url{https://michaelgloeckler.github.io/scope/}

\end{abstract}

% Requires \usepackage{xcolor}
\providecommand{\gci}{}
\renewcommand{\gci}[4][]{%
  $\begin{array}{@{}c@{}}
    #1{#2}\\[-2pt]
    \textcolor{black!55}{\scriptstyle #1{[#3,#4]}}
  \end{array}$}

\begin{figure}[t]
    \centering
    \includegraphics[width=\linewidth]{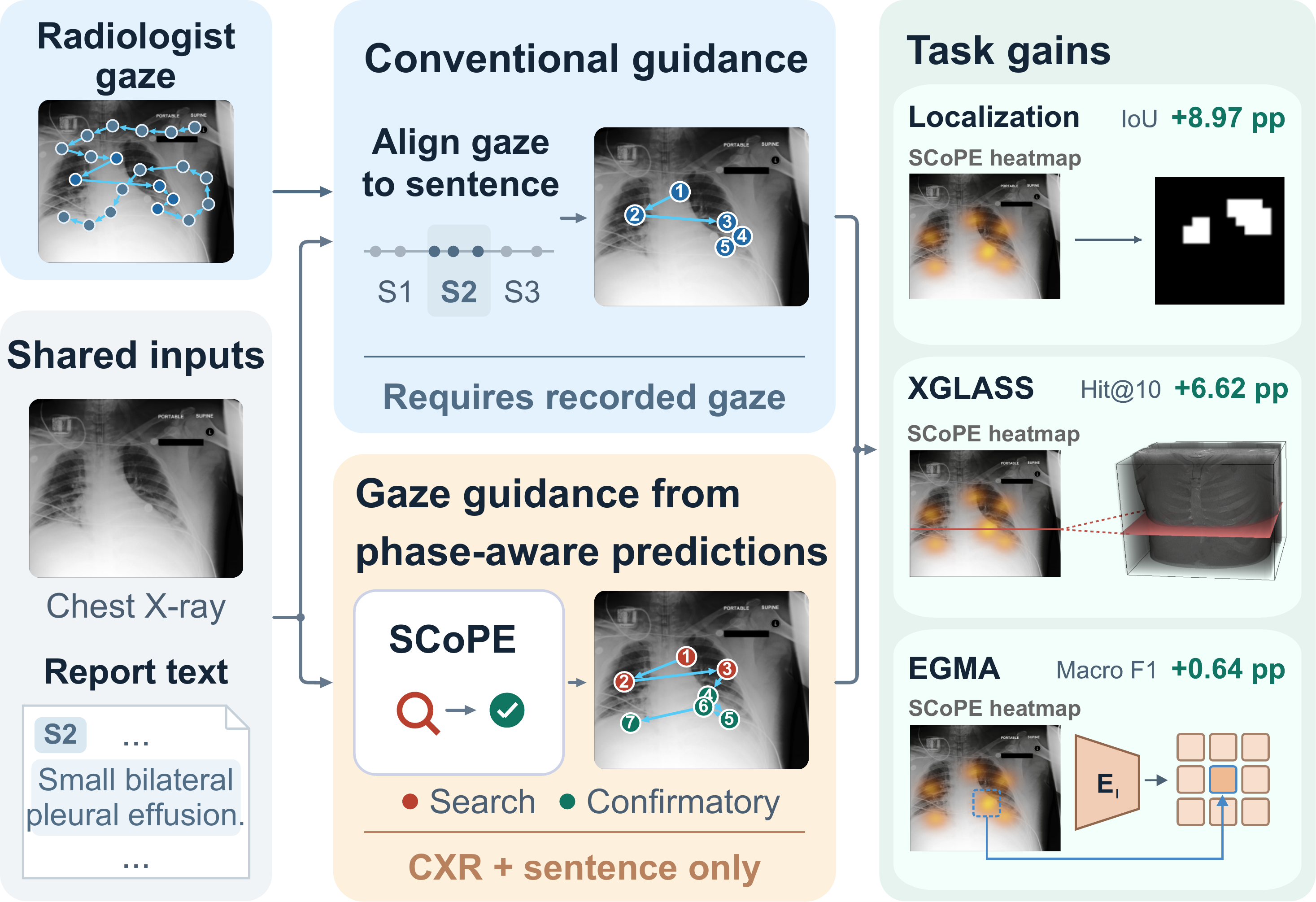}
% \caption{\textbf{Gaze guidance from phase-aware predictions.}
% Conventional sentence-level gaze guidance requires synchronized
% radiologist gaze and reports. SCoPE predicts search and confirmatory
% fixations and outperforms sentence-aligned radiologist gaze as guidance source for
% several gaze-guided medical models.}
\caption{\textbf{Gaze guidance from phase-aware predictions.} Conventional gaze guidance relies on sentence-aligned radiologist gaze, requiring recorded eye tracking and mixing search and confirmation patterns. SCoPE instead predicts phase-aware gaze from images and text, outperforming recorded radiologist gaze without requiring recorded eye tracking on the downstream training datasets.}
    \label{fig:teaser}
\end{figure}

%-------------------------------------------------------------------------
\section{Introduction}
\label{sec:intro}

Medical eye-tracking data is an important source for understanding how radiologists visually interpret medical images~\cite{brunye2019review}. Because gaze reflects where high-resolution foveal information is sampled, it has been used to analyze radiologists' perceptual-cognitive workflows and to characterize diagnostic errors~\cite{wu2019eye}. In chest radiography, datasets such as Eye Gaze Data (EGD)~\cite{karargyris2021creation} and REFLACX~\cite{bigolin2022reflacx} pair chest X-rays (CXRs) and medical reports with recorded gaze. These datasets make gaze especially attractive as supervision, because reports describe clinically meaningful findings, while gaze provides a temporally ordered trace of the image evidence inspected. Radiologist gaze has also been used to guide image--text alignment and downstream tasks, including zero-shot disease classification~\cite{ma2024eye}, abnormality localization~\cite{bigolin2023localization}, and even CT slice prioritization~\cite{glockler2026xglass}.\\

\noindent Despite this progress, existing gaze prediction models typically treat gaze as a homogeneous sequence of fixations~\cite{pham2025gazesearch,fang2024oat,yang2024unifying,awasthi2025modeling}.
In contrast, radiology eye-tracking research describes a global-to-focal viewing process~\cite{kundel1975interpreting,van2017visual}, in which an initial global impression guides subsequent inspection of suspicious regions.
Studies of lung nodule detection further distinguish search, recognition, and decision-related viewing patterns~\cite{rubin2015characterizing}.
These behaviors differ in their spatial and temporal characteristics: early search emphasizes broad image coverage~\cite{van2017visual,brunye2019review} and larger saccades~\cite{over2007coarse}, whereas later inspection involves localized review~\cite{van2017visual} and longer fixation durations~\cite{brunye2019review,over2007coarse}.
Consequently, modeling gaze without explicitly distinguishing these phases may obscure their different characteristics and limit the specificity of gaze-based supervision for diagnostic evidence.

% \underline{S}earch and \underline{Co}nfirmatory \underline{P}atterns in \underline{E}ye-Gaze
% \noindent Motivated by this search-to-confirmation structure, we introduce SCoPE (\textbf{S}earch and \textbf{Co}nfirmation for
% \textbf{P}redicting \textbf{E}ye-Gaze), a phase-aware gaze prediction model for chest radiographs that directly models radiologist viewing behavior. Rather than generating a scanpath with a single homogeneous fixation mechanism, SCoPE separates fixations into search and confirmatory phases using phase-aware fixation-history embeddings, a phase prediction module, and phase-specific fixation heads. The search phase models exploratory image inspection for discovering candidate abnormalities, while the confirmatory phase uses a text-conditioned evidence prior to guide localized inspection of visual evidence for a queried finding. Together, these components jointly predict fixation location, fixation duration, termination, and phase, producing scanpaths that better reflect both where radiologists look and how their gaze supports diagnostic evidence gathering.
\noindent Motivated by the distinct spatial and temporal characteristics of search and confirmation, we introduce SCoPE (\textbf{S}earch and \textbf{Co}nfirmation \textbf{P}atterns in \textbf{E}ye-Gaze predictions), a finding-conditioned gaze prediction model for CXRs which explicitly models exploratory search and confirmatory inspection. Unlike existing approaches SCoPE combines phase-aware fixation history with specialized search and confirmatory prediction heads to generate finding-conditioned scanpaths. While the search head models exploratory viewing, the confirmatory head incorporates a text-conditioned evidence prior to guide fixations toward finding-relevant regions. To address the lack of phase-aware supervision in existing
radiologist gaze datasets, we introduce the Evidence-Grounded
Gaze (EGG) benchmark, which extracts finding-specific scanpaths
and distinguishes exploratory search from evidence confirmation
using annotated abnormality regions.\\
\noindent Our contributions are:
\begin{itemize}
    \item We propose SCoPE, a phase-aware gaze predictor, that
    explicitly models search and confirmation, outperforming
    five existing scanpath predictors on several metrics.
    \item We introduce EGG, a benchmark that improves
    finding-specific evidence grounding and provides
    search and confirmatory phase labels for radiologist scanpaths.
    \item We demonstrate that SCoPE-predicted gaze outperforms sentence-aligned radiologist and competing gaze predictors as guidance for classification, abnormality localization, and CT slice prioritization.
\end{itemize}

\section{Related Work}
\label{sec:related}

\textbf{Visual search datasets.}
For natural images, several task-conditioned gaze datasets extend free-viewing
recordings to visual search and reasoning, including
COCO-Search18~\cite{yang2020predicting},
AiR~\cite{chen2021attention},
VQA-MHUG~\cite{sood2021vqa}, and
CapMIT1003~\cite{zanca2025contrastive}.
In chest radiography, EGD and REFLACX provide
radiologist gaze paired with medical
reports~\cite{karargyris2021creation,bigolin2022reflacx},
but do not directly associate fixations with individual
findings. To obtain finding-specific supervision,
GazeSearch~\cite{pham2025gazesearch} extracts
scanpaths using finding--anatomy relations and
anatomical bounding boxes, while
RadGazeIntent~\cite{pham2025interpreting} models
fixation-level diagnostic intent under different
strategies for examining findings.
Although radiological visual search involves distinct
exploratory and confirmatory
behaviors~\cite{kundel1975interpreting,van2017visual,
rubin2015characterizing}, existing medical gaze
datasets do not model these phases.
Moreover, their anatomical bounding boxes can be
substantially broader than the actual abnormality,
providing imprecise evidence grounding
(Fig.~\ref{fig:EGGvsGazesearch}).
EGG addresses both limitations by introducing
finding-specific scanpaths that explicitly distinguish
search and confirmation while grounding them in
annotated abnormality regions.

\noindent \textbf{Gaze prediction models.}
Natural-image scanpath prediction has progressed from generative and
reinforcement-learning approaches~\cite{assens2018pathgan,yang2020predicting}
to transformer-based models. GazeFormer~\cite{mondal2023gazeformer} predicts fixation coordinates
and durations from image and target-name features,
HAT~\cite{yang2024unifying} predicts successive
fixation maps from foveated visual history, and
OAT~\cite{fang2024oat} uses object-level
attention for scanpath prediction.
For chest radiographs, ChestSearch~\cite{pham2025gazesearch}
adapts HAT to finding-conditioned scanpath prediction and adds a
fixation-duration head, while MedGaze~\cite{awasthi2025modeling}
predicts radiologist scanpaths from radiographs and text.
We instead explicitly model search and confirmation through phase-aware
fixation history and specialized prediction heads, with a text-grounded
evidence prior guiding confirmation.

\noindent \textbf{Gaze-guided learning.}
Human gaze is a valuable source of supervision and therefore has been
used to guide learning on natural images across tasks, such as
image classification~\cite{karessli2017gaze},
object detection~\cite{papadopoulos2014training}, and
image captioning~\cite{takmaz2020generating}.
Similarly, in medical imaging, radiologist gaze has been used to guide image--text alignment for zero-shot
chest X-ray classification in EGMA~\cite{ma2024eye}, supervise abnormality
localization~\cite{bigolin2023localization}, and prioritize CT slices via intensity projections in
XGLASS~\cite{glockler2026xglass}. Across these tasks, we evaluate how effectively SCoPE's
predicted scanpaths guide learning compared with sentence-aligned
radiologist gaze.

\begin{figure*}[t]
    \centering
        \includegraphics[width=\linewidth]{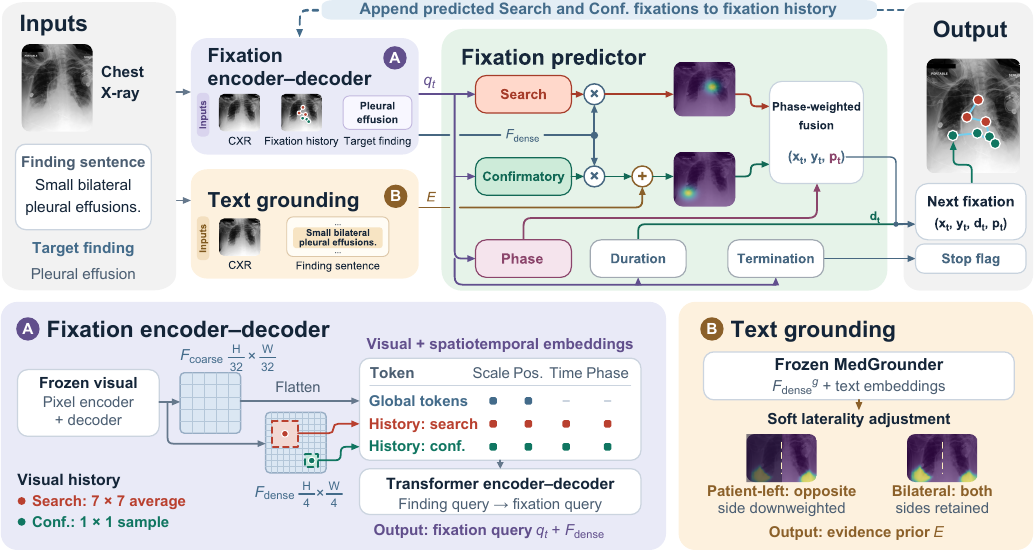}
\caption{\textbf{SCoPE pipeline.}
The fixation encoder--decoder (A) combines global tokens from the
coarse feature map with fixation history from the dense map, sampling
broader neighborhoods for search and local features for confirmation.
Separate search and confirmatory heads predict fixation maps from the
resulting query, with a text-grounded evidence prior (B) guiding the
confirmatory head. The predicted phase probability blends the two maps
to select the next fixation location, while separate heads predict
duration and termination.}
    \label{fig:phase_architecture}
\end{figure*}

\section{Method}
\label{sec:method}

Search and confirmatory fixations exhibit distinct spatial characteristics: exploratory search covers broader image regions, whereas confirmation focuses on localized diagnostic evidence. Modeling these different behaviors with a single prediction head may obscure their phase-specific patterns. SCoPE therefore employs specialized search and confirmatory heads to learn these behaviors separately, with a text-conditioned evidence prior further guiding confirmation toward finding-relevant regions. To predict subsequent fixations in either phase, SCoPE also incorporates phase-aware fixation history, capturing broader spatial context from previous search fixations while preserving local detail from confirmatory fixations. To jointly model these viewing behaviors, SCoPE autoregressively
predicts a scanpath $\mathcal{S}=\{(x_t,y_t,d_t,p_t)\}_{t=1}^{T}$
given a chest radiograph $I$, a finding sentence $s$, and its
target finding $f$. Here, $(x_t,y_t)$ denotes fixation location,
$d_t$ its duration, and $p_t$ the probability of confirmatory
viewing. A separate termination flag determines when scanpath generation
ends. The overall architecture is illustrated in
\Cref{fig:phase_architecture}.

% \noindent Given a chest radiograph $I$, a finding sentence $s$, and
% its target finding $f$, SCoPE autoregressively predicts a
% scanpath $\mathcal{S}=\{(x_t,y_t,d_t,p_t)\}_{t=1}^{T}$,
% where $(x_t,y_t)$ denotes fixation location, $d_t$ duration,
% and $p_t$ the probability of confirmatory viewing.
% A separate termination flag determines when
% generation ends. SCoPE consists of three main components:
% a phase-aware spatiotemporal encoder--decoder, a
% text-grounding module, and a fixation predictor with
% specialized search and confirmatory heads, as shown in
% \Cref{fig:phase_architecture} and detailed in the following
% subsections.

\subsection{Fixation Encoder--Decoder}
\label{sec:fix_encoder}

Similar to ChestSearch~\cite{pham2025gazesearch} and
HAT~\cite{yang2024unifying}, we use a
frozen ResNet-50 backbone with a multi-scale
deformable-attention pixel decoder~\cite{zhu2020deformable} to extract dense image
features at different resolutions. Low-resolution features
provide global image context, while high-resolution features
represent the visual content inspected at previous fixations.

\paragraph{Phase-aware spatiotemporal embeddings.}
For an input image of size $h{\times}w$, we use feature maps
$F_{\mathrm{coarse}}$ and $F_{\mathrm{dense}}$ at resolutions
$\frac{h}{32}{\times}\frac{w}{32}$ and
$\frac{h}{4}{\times}\frac{w}{4}$, respectively.
We flatten $F_{\mathrm{coarse}}$ into global image tokens $G$,
which collectively provide global CXR context. Each token receives
spatial and scale embeddings. The high-resolution map $F_{\mathrm{dense}}$ provides visual
features at previous fixation locations. Motivated by
coarse-to-fine patterns in visual
search~\cite{over2007coarse}, search-history features
aggregate a broader neighborhood, while confirmatory
history retains local detail:
\begin{equation}
    v_i =
    \begin{cases}
        \mathcal{A}_{7}(F_{\mathrm{dense}})(u_i), & z_i=0,\\
        F_{\mathrm{dense}}(u_i), & z_i=1,
    \end{cases}
    \label{eq:phase_history_features}
\end{equation}
where $u_i=(x_i,y_i)$ denotes a previous fixation location,
$z_i$ its search or confirmatory prediction, and $\mathcal{A}_{7}$ denotes
stride-one average pooling over a $7{\times}7$ neighborhood. The fixation-history tokens $H_{t-1}$ are constructed from the
visual features $v_i$ of the preceding fixations. Like the global image tokens $G$, they receive spatial and scale embeddings to encode their locations and scales. Additionally, temporal embeddings encode fixation order, while learned phase embeddings distinguish search from confirmatory viewing.
% The phase representations adapt jointly with the fixation transformer.

\paragraph{Fixation decoder.}
The transformer encoder $\mathcal{E}$ combines the global image tokens
$G$ with the phase-aware fixation-history tokens $H_{t-1}$. The decoder
$\mathcal{D}$ uses the learned finding embedding $e_f$ to attend to
this shared memory and produce the fixation query $q_t$.
\begin{equation}
    q_t = \mathcal{D}\!\left(e_f, \mathcal{E}(G,H_{t-1})\right).
    \label{eq:fixation_decoder}
\end{equation}
The resulting fixation query $q_t$ combines target-finding
information from $e_f$, global image context from $G$, and
spatial, temporal, and phase information from the fixation
history $H_{t-1}$ to guide the next fixation prediction.

\subsection{Text-Grounded Evidence Prior}
\label{sec:phase_grounding}

Since confirmatory fixations should focus on diagnostic evidence relevant to the queried finding, we incorporate a text-conditioned spatial prior into the confirmatory head's logits (\Cref{sec:phase_predictor}). We obtain this prior from a frozen zero-shot MedGrounder~\cite{zhang2026generalised}, conditioned on the radiograph $I$ and finding sentence $s$. We aggregate its predicted masks, apply Gaussian smoothing, and rescale the result to obtain the evidence prior $E(I,s)$. Since medical vision-language models often struggle with anatomical laterality~\cite{wolf2025your}, which we also observe in MedGrounder's predictions, we apply a soft adjustment for explicitly unilateral findings, downweighting evidence inconsistent with the specified patient side while preserving other candidate regions.

% To model the focused evidence inspection described in Sec.~\ref{sec:intro},
% we add a finding-specific spatial prior to the confirmatory head's
% logits (\Cref{sec:phase_predictor}). We obtain the prior from a frozen
% zero-shot MedGrounder~\cite{zhang2026generalised} conditioned on the
% radiograph $I$ and finding sentence $s$. We aggregate its predicted
% masks, smooth them with a Gaussian kernel, and rescale the result to
% obtain the evidence prior $E(I,s)$. To reduce laterality mismatches observed in MedGrounder's predictions, we apply a soft adjustment for explicit unilateral descriptions, downweighting evidence on the
% side inconsistent with the finding sentence. This preserves
% candidate evidence while favoring the specified patient
% side.

% \subsection{Text-Grounded Evidence Prior}
% \label{sec:phase_grounding}

% Radiological image interpretation involves locating
% candidate abnormalities and inspecting their visual
% characteristics for recognition and diagnostic
% evaluation~\cite{kundel1978visual,van2017visual}.
% This distinction motivates providing the confirmatory
% head with finding-specific spatial guidance. Therefore we use a frozen zero-shot
% MedGrounder~\cite{zhang2026generalised}, conditioned on the
% radiograph $I$ and finding sentence $s$, to predict a heatmap
% of candidate evidence regions. We aggregate the predicted masks, apply Gaussian smoothing,
% and rescale the resulting map to obtain a nonnegative
% evidence prior $E(I,s)$. 

\subsection{Fixation Predictor}
\label{sec:phase_predictor}
The fixation predictor receives the decoded fixation query
$q_t$, high-resolution image features $F_{\mathrm{dense}}$,
and the evidence prior $E(I,s)$. It consists of one specialized search and one confirmatory head for fixation prediction, a phase predictor that controls their relative contribution, a duration head to predict dwell time of the fixation and a termination head that determines the end of a scanpath. Together, these heads autoregressively generate the scanpath,
determining where to look next, for how long, and when to stop.

\paragraph{Specialized spatial heads.}
To predict where the next fixation will be, we use the search head $f_s$
and the confirmatory head $f_c$, each implemented as a separate MLP.
The two MLPs project the fixation query $q_t$ into phase-specific
feature vectors $f_s(q_t)$ and $f_c(q_t)$, respectively.
At each location $u=(i,j)$ on the dense feature grid, each head
computes a score by taking the dot product of its projected vector
with the local image feature $F_{\mathrm{dense}}(u)$.
To steer confirmatory fixations toward candidate evidence regions,
the confirmatory head adds the weighted prior $\alpha E(I,s)(u)$
to its score.
\begin{align}
    S_t(u) &= f_s(q_t)^\top F_{\mathrm{dense}}(u),\\
    C_t(u) &= f_c(q_t)^\top F_{\mathrm{dense}}(u)
             + \alpha E(I,s)(u).
    \label{eq:phase_spatial_heads}
\end{align}
We learn $\alpha$ from fixation supervision so the model can calibrate
the strength of the evidence prior relative to the dot-product scores.
Evaluating both heads at every grid location $u$ yields two fixation
prediction maps, $S_t$ for search and $C_t$.

% \paragraph{Specialized spatial heads.}
% Both heads receive the decoded fixation query $q_t$.
% Separate MLPs transform it into search and confirmatory
% feature vectors, which are compared with the high-resolution
% image features at each location $u$ through a dot product.
% The confirmatory head additionally incorporates the
% text-grounded evidence prior:
% \begin{align}
%     S_t(u) &=
%     f_s(q_t)^\top F_{\mathrm{dense}}(u),\\
%     C_t(u) &=
%     f_c(q_t)^\top F_{\mathrm{dense}}(u)
%     + \alpha E(I,s)(u).
%     \label{eq:phase_spatial_heads}
% \end{align}
% Here, $f_s$ and $f_c$ are independent search and confirmatory MLPs, and
% $F_{\mathrm{dense}}(u)$ is the image feature vector at
% location $u$. The learned scalar $\alpha$ controls the
% prior's contribution to the confirmatory scores. Evaluating these scores at every spatial location produces
% two dense maps, $S_t$ and $C_t$, representing the search
% and confirmatory heads' preferences for the next fixation.

\paragraph{Phase-weighted spatial fusion.}
An additional MLP takes the decoded fixation query $q_t$
and the number of previous fixations to predict the
confirmation probability $p_t$. This probability weights
the two heads' spatial predictions:
\begin{equation}
    P_t = \mathcal{U}\!\left(
        (1-p_t)\sigma(S_t)+p_t\sigma(C_t)
    \right),
    \label{eq:phase_spatial_fusion}
\end{equation}
where $\sigma$ denotes sigmoid activation and $\mathcal{U}$
bilinear resizing to image resolution. Confident phase
predictions favor the corresponding head, while probabilities
near $0.5$ give both maps similar influence. At inference, we use the fused map $P_t$ to select the highest-scoring
location as the next predicted fixation.
Following ChestSearch~\cite{pham2025gazesearch}, separate heads predict fixation duration $d_t$ and whether to stop after the current fixation. After each step, we append the predicted fixation location $(x_t,y_t)$ and phase label derived from $p_t$ to the fixation history, from which the updated history tokens $H_t$ are constructed (\cref{sec:fix_encoder}). The encoder--decoder uses $H_t$ to predict the next fixation, and the process repeats until the termination head signals the end of the scanpath, yielding the final predicted scanpath $\mathcal{S}$.

\subsection{Supervision and Training}
\label{sec:phase_supervision}

We train SCoPE end-to-end using annotated fixation histories and phase labels. At each step, the annotated next fixation defines a Gaussian target
map centered at its location, and its phase label identifies it as
search or confirmation. We apply dense focal loss to the fused map for all valid next fixations, while supervising each specialized head only with fixations from its corresponding phase. Binary cross-entropy supervises phase prediction,
class-weighted binary cross-entropy supervises termination, and
Smooth-$L_1$ supervises sampled fixation durations. Termination
supervision also includes completed scanpaths. 
To encourage spatial exploration while allowing localized evidence inspection, we introduce a phase-aware coverage loss inspired by inhibition of return in visual search~\cite{klein1999inhibition}. The loss penalizes overlap with previously visited regions of the same phase in both the fused map and the corresponding specialized head, using a wider penalty region during search than during confirmation. We exempt the neighborhood of the annotated next fixation from this penalty, allowing the model to reproduce revisits observed in radiologist gaze.
We minimize a weighted sum of the losses while keeping the image feature extractor and MedGrounder frozen. The supplementary material provides further details about all losses, loss weighting, and other training details.

% Inspired by inhibition of return in visual
% search~\cite{klein1999inhibition}, we use a phase-aware coverage
% loss that penalizes overlap with previously visited regions of the
% same phase in both the fused map and the corresponding head.
% The penalty covers a wider area during search than during
% confirmation and exempts the neighborhood of the annotated next
% fixation so the model can learn to reproduce radiologists' revisit without punishment.

\newcommand{\mstd}[3][]{%
  \begingroup
  \def\sdstyle{#1}%
  \def\underlinestyle{\underline}%
  \ifx\sdstyle\underlinestyle
    \def\sdstyle{}%
  \fi
  \ensuremath{%
    #1{#2}\,%
    {\color{black!65}\scriptstyle \pm \sdstyle{#3}}%
  }%
  \endgroup
}

% Requires booktabs and xcolor.
% Point estimate above, smaller gray CI below.
% Optional formatting applies to both lines.
\providecommand{\egmadelta}[4][]{%
  $\begin{array}{@{}c@{}}
    #1{#2}\\[-2pt]
    \color{black!65}\scriptstyle #1{[#3,#4]}
  \end{array}$%
}

%-------------------------------------------------------------------------

\section{EGG: Evidence-Grounded Gaze}
\label{sec:benchmark}

Training SCoPE requires finding-specific scanpaths that distinguish exploratory search from localized evidence inspection. We construct phase-annotated supervision from REFLACX~\cite{bigolin2022reflacx}, which provides chest radiographs, synchronized gaze recordings and report transcriptions, as well as radiologist-annotated abnormality ellipses. These ellipses define evidence areas of interest (AOIs), linking gaze fixations to the visual evidence of reported findings. As REFLACX does not provide ground-truth phase annotations, we derive behaviorally motivated proxy labels for search and confirmation from gaze patterns and annotated evidence regions. Together with sentence timestamps, these labels enable phase-aware scanpath extraction without additional manual annotations.

\subsection{Finding--Evidence Alignment}

For each report sentence, we retain positive findings with corresponding radiologist-annotated abnormality ellipses in REFLACX~\cite{bigolin2022reflacx}, which serve as finding-specific evidence AOIs. Following EGMA and XGLASS~\cite{ma2024eye,glockler2026xglass} we associate each finding with gaze recorded around its verbal description using synchronized sentence timestamps. For a sentence spoken during $[t_{\mathrm{start}},t_{\mathrm{end}}]$, we collect gaze from $[t_{\mathrm{start}}-2\,\mathrm{s},t_{\mathrm{end}}]$. Following XGLASS, the two-second pre-speech buffer accounts for visual inspection preceding verbalization, consistent with anticipatory gaze in speech production~\cite{griffin2000eyes}. If this window does not yield a valid scanpath, we retry with a three-second buffer. When competing finding-sentences share identical evidence ellipses, we retain those with the highest radiologist-provided certainty, preserving ties. We also correct laterality mismatches: when separate left- and right-sided sentences for the same finding share ellipses spanning both sides of the image, we retain only those consistent with each sentence's patient laterality. This correction is restricted to explicit unilateral descriptions; bilateral and ambiguous cases remain unchanged.

\subsection{Phase-Aware Scanpath Extraction}

\begin{figure}[t]
  \centering
  \includegraphics[width=\linewidth]{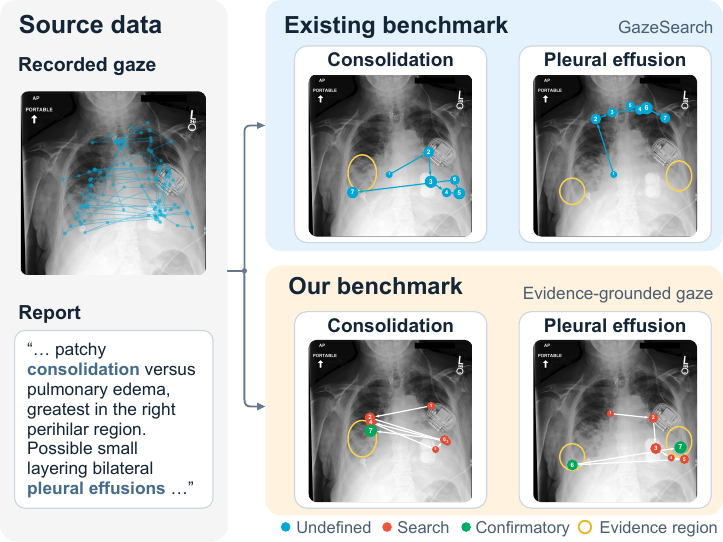}
  \caption{\textbf{Finding-specific gaze in GazeSearch and EGG.}
  A radiologist's gaze stream spans multiple reported findings. GazeSearch~\cite{pham2025gazesearch} uses anatomical bounding boxes
  to extract finding-specific scanpaths with undefined phases (blue).
  EGG uses annotated abnormality regions (yellow) to distinguish
  search (red) and confirmatory (green) fixations for each finding.}
  \label{fig:EGGvsGazesearch}
\end{figure}

\noindent\textbf{Fixation detection and scoring.}
We detect fixations using I-DT~\cite{salvucci2000identifying}
and adapt the dispersion threshold to the gaze spread of each
sentence-aligned window, as threshold choice affects fixation
identification~\cite{blignaut2009fixation}.
To derive behaviorally motivated proxy phase
labels~\cite{hooge2025fundamentals,malcolm2009effects}, we identify fixations outside
the matched evidence AOIs as potential search candidates and
those inside as potential confirmatory candidates.
Both candidate types are ranked by relevance scores from local fixation density, duration, and spatial redundancy. Search favors shorter, more
dispersed fixations and penalizes redundancy over a broader
scale (${\sim}2^\circ$) than confirmation (${\sim}1^\circ$),
consistent with coarse-to-fine visual
search~\cite{over2007coarse,pham2025gazesearch,kundel1978visual}.
Confirmation places greater weight on longer dwell times,
associated with closer inspection in chest
radiography~\cite{kundel1978visual,kundel1989searching}.

\noindent\textbf{Evidence pivot and selection.}
Following GazeSearch~\cite{pham2025gazesearch}, we extract seven-fixation scanpaths, a length motivated by the observation that 95\% of COCO-Search18 scanpaths contain fewer than seven fixations. We require at least one fixation inside a matched evidence AOI and retain the highest-scoring fixation in each visited AOI. Inspired by the use of the first target fixation to distinguish scanning from verification~\cite{malcolm2009effects}, we define the earliest retained evidence fixation as a pivot separating the proxy search and confirmatory phases. We then greedily fill the remaining slots with search candidates before the pivot and confirmatory candidates after it. Selection favors candidates near the pivot in fixation order~\cite{mello2006problem} and gives a soft bonus to the underrepresented phase before returning the selected fixations in temporal order.

\noindent\textbf{Benchmark statistics.} EGG contains 2,999 sentence-level
records (1,967 train, 343 validation, and 689 test). On shared
image--finding pairs, EGG achieves 96.9\% evidence-region recall (ERR),
compared with 72.1\% for GazeSearch (\Cref{tab:evidence_aoi_alignment}).
We retain one fixation per visited ellipse, but some ellipses
receive no direct fixation within the gaze window and may be only
perceived peripherally and therefore evidence-region recall remains below 100\%. The supplementary material provides
scoring equations, parameter values, and additional benchmark statistics and examples.

\begin{table}[t]
\centering
\caption{\textbf{Evidence-AOI alignment.} Comparison of how well finding-specific scanpaths extracted by each benchmark align with the corresponding annotated abnormality regions. Evaluated on 1,137 shared image--finding pairs of each benchmark.}
\label{tab:evidence_aoi_alignment}
\setlength{\tabcolsep}{10pt}
\begin{tabular}{lcccc}
\toprule
Method  & \makecell{Fixations\\in AOI} & \makecell{ERR} & \makecell{Dwell\\in AOI} \\
\midrule
GazeSearch & 32.6 & 72.1 & 35.5 \\
Ours & \textbf{59.2} & \textbf{96.9} & \textbf{64.1} \\
\bottomrule
\end{tabular}
\end{table}

% ----------------------------------------------------------------------------------------------------------------
\section{Experiments}
\label{sec:experiments}

\newcommand{\methodvenue}[3]{%
  \begin{tabular}[c]{@{}l@{}}
    #1~\cite{#2}\\[-2pt]
    {\scriptsize\textcolor{gray}{#3}}
  \end{tabular}%
}

\begin{table*}[t]
\centering
\small
\caption{\textbf{Gaze prediction accuracy on the EGG test records.}
Entries report point estimates with 95\% patient-cluster
bootstrap confidence intervals (10,000 resamples across
99 patients), conditional on fixed checkpoints and predictions.
MM averages four spatial components without duration,
or all five components with duration.
Best estimates are bold; second-best are underlined.}
\label{tab:main_gaze_prediction_ci}
\setlength{\tabcolsep}{2pt}
\renewcommand{\arraystretch}{1.15}

\begin{tabular*}{\textwidth}{@{\extracolsep{\fill}}l*{9}{c}@{}}
\toprule
\multirow{2}{*}[-0.3em]{Method}
& \multicolumn{2}{c}{ScanMatch $\uparrow$}
& \multicolumn{2}{c}{MultiMatch $\uparrow$}
& \multirow{2}{*}[-0.3em]{SED $\downarrow$}
& \multirow{2}{*}[-0.3em]{STDE $\uparrow$}
& \multirow{2}{*}[-0.3em]{ERR $\uparrow$}
& \multicolumn{2}{c}{Overall $\uparrow$} \\
\cmidrule(lr){2-3}
\cmidrule(lr){4-5}
\cmidrule(lr){9-10}
& w/o Dur. & w/ Dur.
& w/o Dur. & w/ Dur.
& & & & w/o Dur. & w/ Dur. \\
\midrule

\methodvenue{OAT}{fang2024oat}{ECCV 2024}
& \gci{.298}{.290}{.306}
& --
& \gci{.822}{.820}{.824}
& --
& \gci{6.017}{5.968}{6.065}
& \gci{.789}{.785}{.793}
& \gci{.640}{.606}{.673}
& \gci{4.414}{4.363}{4.463}
& -- \\

\methodvenue{HAT}{yang2024unifying}{CVPR 2024}
& \gci{.305}{.294}{.317}
& --
& \gci{.818}{.813}{.822}
& --
& \gci{5.988}{5.902}{6.075}
& \gci{.793}{.787}{.799}
& \gci{.702}{.657}{.745}
& \gci{4.473}{4.407}{4.535}
& -- \\

\methodvenue{GazeFormer}{mondal2023gazeformer}{CVPR 2023}
& \gci{.336}{.320}{.352}
& \gci{.284}{.270}{.298}
& \gci{.837}{.831}{.843}
& \gci{.808}{.802}{.813}
& \gci{5.674}{5.544}{5.807}
& \gci{.822}{.815}{.829}
& \gci{.662}{.611}{.710}
& \gci{4.601}{4.515}{4.685}
& \gci{5.575}{5.478}{5.669} \\

\methodvenue{MedGaze}{awasthi2025modeling}{Sci. Rep. 2025}
& \gci[\underline]{.360}{.346}{.374}
& \gci[\underline]{.309}{.296}{.322}
& \gci[\underline]{.843}{.839}{.848}
& \gci[\underline]{.811}{.806}{.815}
& \gci[\underline]{5.588}{5.465}{5.716}
& \gci[\underline]{.828}{.823}{.832}
& \gci{.720}{.671}{.766}
& \gci{4.722}{4.645}{4.794}
& \gci[\underline]{5.711}{5.625}{5.793} \\

\methodvenue{ChestSearch}{pham2025gazesearch}{WACV 2025}
& \gci{.357}{.344}{.371}
& \gci{.296}{.283}{.309}
& \gci{.833}{.828}{.838}
& \gci{.796}{.791}{.800}
& \gci{5.633}{5.517}{5.744}
& \gci{.811}{.805}{.817}
& \gci[\underline]{.805}{.767}{.840}
& \gci[\underline]{4.741}{4.681}{4.799}
& \gci{5.684}{5.612}{5.753} \\

\midrule
Ours
& \gci[\mathbf]{.389}{.376}{.402}
& \gci[\mathbf]{.340}{.329}{.352}
& \gci[\mathbf]{.844}{.839}{.850}
& \gci[\mathbf]{.817}{.812}{.821}
& \gci[\mathbf]{5.476}{5.369}{5.584}
& \gci[\mathbf]{.830}{.825}{.835}
& \gci[\mathbf]{.854}{.820}{.884}
& \gci[\mathbf]{4.903}{4.837}{4.962}
& \gci[\mathbf]{5.949}{5.874}{6.017} \\

\bottomrule
\end{tabular*}
\end{table*}

We evaluate SCoPE on three questions: how closely its
finding-conditioned scanpaths match radiologist gaze,
which model components contribute to that performance,
and whether its predicted fixations provide useful
guidance for downstream tasks.

\subsection{Experimental Setup}

% \noindent\textbf{Baselines.}
% We compare SCoPE with three scanpath models developed for natural
% images (HAT, GazeFormer, and OAT) and two developed for chest
% radiographs (ChestSearch and MedGaze). All baselines use the same
% EGG training and validation splits as SCoPE and are evaluated on
% all 689 test records. To adapt GazeFormer to chest radiographs, we
% use BioMedCLIP to encode the image and target finding name. For OAT,
% we replace object crops with a fixed grid of CXR patches and represent
% the target finding with a BioMedCLIP embedding. We initialize HAT
% with pretrained visual features and train its scanpath predictor on
% EGG. For the medical baselines, we fine-tune their pretrained checkpoints on EGG.

\noindent\textbf{Baselines.}
We compare SCoPE with three natural-image scanpath predictors (HAT, GazeFormer, OAT) and two medical predictors (ChestSearch, MedGaze). All baselines use the same EGG training and validation splits and are evaluated on 689 test records. For medical adaptation we adapt GazeFormer using BioMedCLIP~\cite{zhang2023biomedclip} image and target-finding embeddings, while OAT replaces object crops with fixed-grid CXR patches and uses BioMedCLIP target embeddings. HAT is initialized with pretrained visual features and trained on EGG, while ChestSearch and MedGaze are fine-tuned from their medical pretrained checkpoints.

% \paragraph{Baselines.}
% We compare SCoPE with two scanpath models developed for natural images and two developed specificaly for chest radiographs. Among the natural-image models, HAT~\cite{yang2024unifying} uses a transformer with foveated visual history to predict successive fixation maps, while GazeFormer~\cite{mondal2023gazeformer} predicts fixation coordinates and durations from ResNet-50 image features and RoBERTa target-name embeddings. To adapt it to chest radiographs, we use BioMedCLIP to encode both the image and the target finding name, retaining GazeFormer's
% transformer-based scanpath predictor pipeline simialr to GazeSearch~\cite{pham2025gazesearch} in theire evaluation. Among the medical models, ChestSearch~\cite{pham2025gazesearch} adapts HAT to finding-conditioned gaze prediction on chest radiographs and adds a fixation-duration head. MedGaze~\cite{awasthi2025modeling} predicts radiologist scanpaths from chest radiographs and text. All four baselines use the same EGG training, validation, and test splits as SCoPE. We fine-tune ChestSearch and MedGaze from existing scanpath checkpoints and train the HAT and GazeFormer scanpath predictors on EGG using pretrained feature extractors. We evaluate all models on the same 689 test records and omit duration-dependent scores for HAT because it naturally does not predict fixation duration. 
% % Model-specific training details are provided in the supplementary material.

\noindent\textbf{Evaluation metrics.}
ScanMatch (SM) aligns fixation sequences with and without duration~\cite{cristino2010scanmatch}. String Edit Distance (SED) measures edits between grid-encoded scanpaths~\cite{wagner1974string}, while Scaled Time-Delay Embedding similarity (STDE) compares spatial subsequences~\cite{wang2011simulating}. MultiMatch (MM) compares scanpath shape, saccade direction and length, fixation position, and duration~\cite{dewhurst2012depends,jarodzka2010vector}. We average four spatial components without duration or all five with duration. Evidence-Region Recall (ERR) measures the fraction of annotated evidence regions visited by predicted fixations. The Overall score combines all metrics, weighting SED
by $-0.1$ for scale and opposite directionality.

\subsection{Scanpath Prediction Results}

SCoPE achieves the best point estimate on every metric
in \Cref{tab:main_gaze_prediction_ci}. It improves
ScanMatch over MedGaze from $0.360$ to $0.389$ without
duration and from $0.309$ to $0.340$ with duration,
showing closer agreement with radiologists' fixation
sequences under both scoring settings. SCoPE also
improves duration-aware MultiMatch from $0.811$ to
$0.817$ and reduces SED from $5.588$
to $5.476$. It reaches more of the annotated evidence
for the queried finding as well, with ERR increasing
from $0.805$ for ChestSearch to $0.854$. Gains in fixation order, scanpath geometry, and
evidence-region recall support SCoPE's distinction between
search and confirmatory fixations for finding-specific
gaze prediction.

\begin{figure*}[t]
  \centering
    \includegraphics[width=\linewidth]{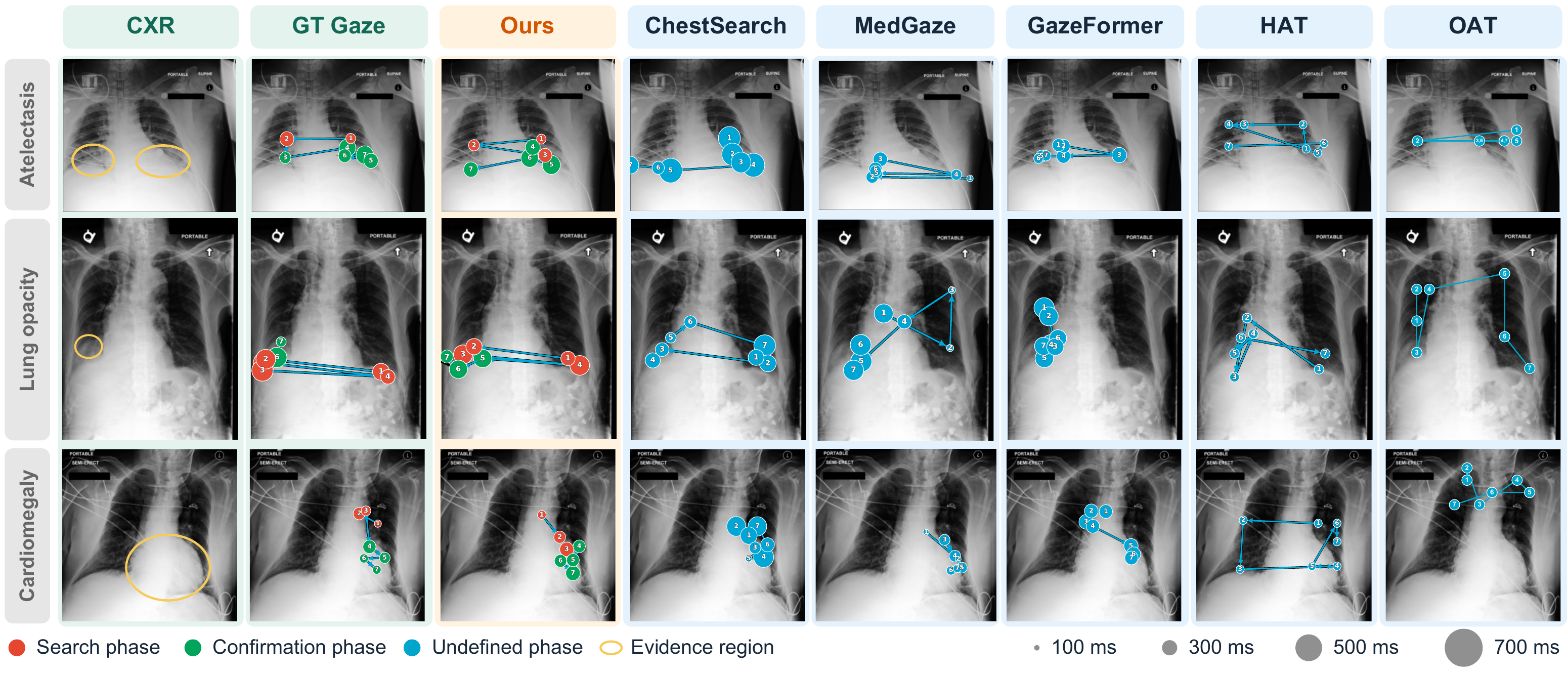}
\caption{\textbf{Qualitative comparison of gaze prediction.}
GT Gaze shows finding-specific radiologist scanpaths alongside
model predictions for atelectasis, lung opacity, and cardiomegaly. Numbers indicate fixation order; red and green denote search and confirmation phase, while blue indicates undefined phases. Circle size represents duration; HAT and OAT use fixed marker sizes because they predict no durations.}
  \label{fig:qualitative}
\end{figure*}

\noindent\textbf{Qualitative comparison.}
\Cref{fig:qualitative} shows that SCoPE captures both the overall
trajectory of the radiologist's scanpath and its progression from search
to confirmation. In the atelectasis and lung opacity examples,
SCoPE follows the radiologist's search across both lungs and
concentrates its confirmatory fixations near the lung bases. In the
cardiomegaly example, the radiologist's fixations follow the cardiac
silhouette from top to bottom, a pattern SCoPE also reproduces.
These examples suggest that SCoPE learns search and confirmatory gaze
patterns similar to those of radiologists.

% \paragraph{Effect of evidence priors.}
% \Cref{tab:prior_supervision} compares spatial priors that
% guide the confirmatory fixation head toward evidence for
% the queried finding. Adding laterality adjustment to frozen
% zero-shot MedGrounder improves ERR from $0.822$ to $0.854$.
% For the supervised variant, we fine-tune MedGrounder using
% the ground-truth abnormality ellipses in the REFLACX training
% data as localization targets. The oracle instead constructs
% the prior directly from the annotated ellipses at inference,
% providing an upper-bound reference for evidence localization.
% The supervised and oracle priors increase ERR to $0.888$
% and $0.950$, respectively. The oracle also achieves the
% highest ScanMatch, while the frozen prior with laterality
% adjustment yields the highest MultiMatch. In the main
% baseline comparison, SCoPE uses only the frozen zero-shot
% MedGrounder prior with laterality adjustment, so the
% reported gains do not rely on additional ellipse supervision
% for the grounder or access to test-time ellipse annotations.

\noindent\textbf{Effect of evidence priors.}
\Cref{tab:prior_supervision} evaluates the effect of
evidence prior quality on the gaze prediction quality of SCoPE. Adding laterality
adjustment to frozen zero-shot MedGrounder improves
ERR from $0.822$ to $0.854$ without additional training.
To assess the potential of stronger evidence grounding,
we additionally evaluate a supervised MedGrounder
fine-tuned on REFLACX training ellipses and an oracle
using ground-truth ellipses at inference. These improve
ERR to $0.888$ and $0.950$, respectively, indicating
that evidence grounding remains a bottleneck with
substantial room for improvement. However, for a fair comparison
with baselines that do not use ground-truth ellipse
supervision, we use only frozen MedGrounder with
laterality adjustment in all main experiments.

\begin{table}[h]
\centering
\caption{\textbf{Effect of evidence prior quality.}
Comparison of evidence priors on the EGG test set.
SM and MM include fixation duration. The oracle uses
ground-truth ellipses at inference.}
\label{tab:prior_supervision}
\setlength{\tabcolsep}{4pt}
\renewcommand{\arraystretch}{1.08}
\resizebox{\columnwidth}{!}{%
\begin{tabular}{lcccccc}
\toprule
Prior & SM $\uparrow$ & MM $\uparrow$ & SED $\downarrow$ &
STDE $\uparrow$ & ERR $\uparrow$ & Overall $\uparrow$ \\
\midrule
MedGrounder
& 0.319 & 0.812 & 5.601 & 0.813 & 0.822 & 5.825 \\
MedGrounder + lat$^{\dagger}$
& 0.340 & \textbf{0.817} & 5.476 &
  0.830 & 0.854 & 5.949 \\
Supervised MedGrounder
& \underline{0.344} & \underline{0.816} & \underline{5.399} &
  \underline{0.832} & \underline{0.888} &
  \underline{5.993} \\
\midrule
Oracle
& \textbf{0.369} & 0.811 & \textbf{5.204} &
  \textbf{0.838} & \textbf{0.950} & \textbf{6.151} \\
\bottomrule
\multicolumn{7}{l}{\footnotesize
$^{\dagger}$ Used in all main experiments for fair comparison,
without additional ellipse supervision.}
\end{tabular}%
}
\end{table}

\newcommand{\ablYes}{\ding{51}}
\newcommand{\ablNo}{\ding{55}}

\subsection{Ablation Studies}

To examine the contribution of each component
(\Cref{tab:component_ablation}), we progressively add
components to the base architecture~\cite{pham2025gazesearch}. Introducing separate search
and confirmatory heads improves the Overall score
from $5.684$ to $5.794$. Adding the evidence prior further
increases it to $5.897$, while phase-conditioned visual
history yields a slight improvement to $5.900$.
Finally, incorporating phase embeddings raises the Overall score
to $5.949$. The effects vary by metric. For example,
adding phase-conditioned visual history improves ERR
while slightly reducing SED performance and MultiMatch, possibly because finer-grained confirmatory history features encourage fixations toward evidence regions favoring evidence coverage over exact scanpath similarity.

% To examine the contribution
% of each component (\Cref{tab:component_ablation}).
% Replacing the separate search and confirmatory heads with
% a shared head reduces duration-aware Overall from $5.949$
% to $5.895$. Removing phase-conditioned visual history or
% phase embeddings reduces it to $5.902$ and $5.900$,
% respectively. Removing the evidence prior produces the
% largest decrease, to $5.822$. The effects vary by metric.
% For example, removing phase embeddings slightly improves
% ERR while reducing ScanMatch and Overall.

\begin{table}[h]
\centering
\caption{\textbf{Component ablation on EGG.}
Components are added progressively:
\textit{Split}: separate fixation heads;
\textit{Prior}: frozen MedGrounder + laterality correction;
\textit{History}: phase-conditioned visual history;
\textit{Phase}: learnable fixation-phase embeddings.
SM and Overall include duration; MM averages all five components.}
\label{tab:component_ablation}
\setlength{\tabcolsep}{3pt}
\renewcommand{\arraystretch}{1.12}
\resizebox{\columnwidth}{!}{%
\begin{tabular}{cccc|cccccc}
\toprule
Split & Prior & History & Phase
& SM $\uparrow$
& MM $\uparrow$
& SED $\downarrow$
& STDE $\uparrow$
& ERR $\uparrow$
& Overall $\uparrow$ \\
\midrule
\ablNo & \ablNo & \ablNo & \ablNo
& 0.296 & 0.795 & 5.628 & 0.811 & 0.807 & 5.684 \\

\ablYes & \ablNo  & \ablNo  & \ablNo
& 0.315 & 0.806 & 5.628 & 0.816 & 0.831 & 5.794 \\

\ablYes & \ablYes & \ablNo  & \ablNo
& 0.332 & 0.811 & \underline{5.528}
& 0.828 & 0.852 & 5.897 \\

\ablYes & \ablYes & \ablYes & \ablNo
& 0.334 & 0.810 & 5.579
& \underline{0.829} & \textbf{0.860} & 5.900 \\

% \ablYes & \ablYes & \ablNo  & \ablYes
% & 0.334 & \underline{0.814} & 5.565
% & 0.826 & 0.848 & \underline{5.902} \\

% \ablNo & \ablYes & \ablYes & \ablYes
% & \underline{0.337} & 0.812 & 5.536
% & \textbf{0.832} & 0.835 & 5.895 \\

\ablYes & \ablYes & \ablYes & \ablYes
& \textbf{0.340} & \textbf{0.817} & \textbf{5.476}
& \textbf{0.830} & \underline{0.854} & \textbf{5.949} \\
\bottomrule
\end{tabular}%
}
\end{table}

\NewDocumentCommand{\gcibaseline}{O{} m m m}{%
  \begin{tabular}[c]{@{}c@{}}
    $\displaystyle #1{#2}$\\[-1pt]
    {\scriptsize $[#3,#4]$}
  \end{tabular}%
}

\begin{table*}[t]
\centering
\small
\caption{\textbf{Downstream performance across guidance sources.}
Comparison of sentence-aligned radiologist gaze, MedGrounder evidence maps, and predicted scanpaths from and the three best gaze predictors across different medical image analysis tasks. Values report point estimates with 95\% bootstrap confidence intervals (10,000 resamples). Best point estimates are bold; second-best are underlined.}
\label{tab:downstream_baseline_test}
\setlength{\tabcolsep}{3pt}
\renewcommand{\arraystretch}{1.15}
\begin{tabular*}{\textwidth}{@{\extracolsep{\fill}}lcccccccc@{}}
\toprule
& \multicolumn{2}{c}{EGMA / CheXpert}
& \multicolumn{3}{c}{Localization / EGG}
& \multicolumn{3}{c}{XGLASS / ReXGroundingCT} \\
\cmidrule(lr){2-3}
\cmidrule(lr){4-6}
\cmidrule(lr){7-9}
\raisebox{0.9em}[0pt][0pt]{Guidance}
& Acc. $\uparrow$ & Macro F1 $\uparrow$
& IoU $\uparrow$ & PG $\uparrow$ & AUROC $\uparrow$
& Hit@10 $\uparrow$ & AR@10 $\uparrow$ & FHR $\downarrow$ \\
\midrule

Sentence-aligned gaze
& \gci[\underline]{58.50}{55.40}{61.62}
& \gci{56.99}{53.80}{60.15}
& \gci{12.04}{10.73}{13.41}
& \gci{41.84}{36.67}{47.02}
& \gci{59.10}{54.70}{63.41}
& \gci{51.57}{45.26}{57.65}
& \gci{8.69}{7.29}{10.17}
& \gci[\underline]{24.02}{20.13}{28.15} \\

\methodvenue{MedGrounder}{zhang2026generalised}{IEEE TMI 2026}
& \gci{58.00}{54.89}{61.09}
& \gci{55.91}{52.70}{59.07}
& \gci{6.67}{5.63}{7.75}
& \gci{33.36}{29.02}{37.37}
& \gci{61.10}{55.98}{66.25}
& \gci[\underline]{55.40}{49.30}{61.30}
& \gci{8.56}{7.29}{9.88}
& \gci{24.95}{20.77}{29.43} \\

\methodvenue{GazeFormer}{mondal2023gazeformer}{CVPR 2023}
& \gci{58.10}{55.03}{61.22}
& \gci{56.76}{53.63}{59.91}
& \gci[\underline]{17.21}{15.38}{18.96}
& \gci{41.07}{36.68}{45.39}
& \gci{61.15}{56.77}{65.86}
& \gci{53.31}{47.04}{59.66}
& \gci[\mathbf]{9.30}{7.61}{11.15}
& \gci{25.86}{21.67}{30.35} \\

\methodvenue{MedGaze}{awasthi2025modeling}{Sci. Rep. 2025}
& \gci[\underline]{58.50}{55.42}{61.59}
& \gci{56.89}{53.73}{60.03}
& \gci{13.61}{11.99}{15.29}
& \gci{39.61}{33.91}{45.46}
& \gci{57.18}{52.56}{61.70}
& \gci{52.96}{46.81}{59.04}
& \gci[\underline]{9.26}{7.77}{10.83}
& \gci{28.69}{23.95}{33.71} \\

\methodvenue{ChestSearch}{pham2025gazesearch}{WACV 2025}
& \gci[\underline]{58.50}{55.41}{61.55}
& \gci[\underline]{57.26}{54.08}{60.36}
& \gci{13.50}{11.78}{15.16}
& \gci[\underline]{47.01}{40.87}{52.76}
& \gci[\underline]{64.03}{60.20}{67.85}
& \gci{45.99}{39.71}{52.10}
& \gci{8.47}{6.83}{10.23}
& \gci{28.76}{24.51}{33.39} \\

\midrule

\textbf{Ours}
& \gci[\mathbf]{59.10}{55.98}{62.18}
& \gci[\mathbf]{57.63}{54.45}{60.77}
& \gci[\mathbf]{21.01}{19.22}{22.77}
& \gci[\mathbf]{51.07}{45.48}{56.51}
& \gci[\mathbf]{66.85}{62.20}{71.43}
& \gci[\mathbf]{58.19}{51.94}{64.33}
& \gci{8.35}{7.18}{9.58}
& \gci[\mathbf]{22.71}{18.88}{26.87} \\

\bottomrule
\end{tabular*}
\end{table*}

\section{Downstream Applications}
\label{sec:downstream}

To demonstrate the practical utility of SCoPE, we evaluate its predicted gaze in three downstream
applications: image--text alignment for zero-shot
classification with EGMA~\cite{ma2024eye},
gaze-supervised abnormality localization following
Bigolin Lanfredi et al.~\cite{bigolin2023localization},
and CT slice prioritization with
XGLASS~\cite{glockler2026xglass}.

\noindent \textbf{Datasets.}
SCoPE and the competing scanpath predictors are trained on the
EGG training set, derived from REFLACX~\cite{bigolin2022reflacx}.
To separate downstream training from scanpath training, we train
EGMA and the localization model on EGD~\cite{karargyris2021creation}.
We evaluate zero-shot classification on the CheXpert
$5{\times}200$ cohort~\cite{irvin2019chexpert,huang2021gloria}
and abnormality localization on a held-out subset of EGG, where
REFLACX abnormality ellipses provide ground-truth regions.
CT slice prioritization follows the XGLASS protocol on
ReXGroundingCT~\cite{baharoon2026rexgroundingct}.
Further details are provided in the supplementary material.

% \noindent \textbf{Guidance construction.}
% We retain the original downstream architectures and
% training protocols, adapting only the gaze supervision.
% EGMA and localization use sentence-aligned radiologist
% fixations, which we convert into normalized Gaussian
% heatmaps~\cite{le2013methods}.
% As Gaussian bandwidth can affect evaluation
% outcomes~\cite{bylinskii2018different}, we select
% rendering parameters for each guidance source based on
% validation performance. For SCoPE, we additionally evaluate
% phase-dependent Gaussian widths and amplitudes, with
% selected settings favoring narrower search Gaussians
% (2 px, amplitude 0.25) and broader confirmatory
% Gaussians (8--10 px).
% XGLASS uses its released sentence-aligned importance
% maps, while MedGrounder directly provides spatial
% priors. Full rendering details and validation results
% are provided in the supplementary.

\noindent\textbf{Guidance construction.}
We retain the original downstream architectures and training protocols, varying only the gaze guidance. For EGMA and localization, sentence-aligned radiologist fixations and predicted scanpaths are converted into normalized Gaussian heatmaps~\cite{le2013methods}. Since Gaussian bandwidth affects evaluation outcomes~\cite{bylinskii2018different}, we select rendering parameters for each guidance source on validation data. For SCoPE, we additionally consider phase-dependent Gaussian widths and amplitudes, with selected settings favoring narrower search Gaussians (2 px, amplitude 0.25) and broader confirmatory Gaussians (8--10 px). XGLASS uses its released sentence-aligned importance maps, while MedGrounder directly provides spatial priors. Rendering details and validation results are provided in the supplementary.

% % \paragraph{Results.}
% \noindent \textbf{Results.}
% \Cref{tab:downstream_baseline_test} shows that SCoPE achieves the
% highest performance in seven of eight downstream
% metrics. For EGMA, predicted gaze slightly improves
% zero-shot accuracy and macro F1 over sentence-aligned
% gaze. The largest gains occur in abnormality localization,
% where SCoPE improves both IoU and pointing-game accuracy
% (PG)~\cite{zhang2018top}, which measures whether the predicted maximum falls
% within the annotated abnormality region.
% On XGLASS, SCoPE improves Hit@10~\cite{glockler2026xglass}, measuring whether at
% least one relevant slice appears among the top ten predicted slices,
% and reduces first-hit rank (FHR), indicating earlier
% retrieval of relevant CT slices. Although average
% recall at ten (AR@10) decreases slightly, Hit@10 more
% directly reflects the primary prioritization objective
% of identifying at least one relevant slice~\cite{glockler2026xglass}. To further assess SCoPE as downstream gaze guidance,
% we compare it with predictions from the three best baselines GazeFormer, MedGaze,
% and ChestSearch (see supplementary). Relative to
% sentence-aligned radiologist gaze, SCoPE improves seven
% of eight metrics, versus three to four for the other
% predictors. SCoPE achieves a median relative gain of
% $9.15\%$, while the other predictors show more comparable
% performance, with median relative changes ranging
% from $-0.09\%$ to $1.49\%$.

\noindent\textbf{Results.}
\Cref{tab:downstream_baseline_test} shows that SCoPE achieves the best point estimates in seven of eight downstream metrics, outperforming sentence-aligned radiologist gaze and competing gaze predictors on most measures. This suggests that improvements in scanpath prediction shown in~\cref{tab:main_gaze_prediction_ci}, also translate into more effective supervision for downstream medical image analysis. For EGMA, SCoPE slightly improves zero-shot classification accuracy and macro F1, indicating that the benefits of our predicted gaze are less pronounced for image-level classification. The largest gains occur in abnormality localization, where SCoPE improves IoU from 17.21\% for the strongest competing predictor, GazeFormer, to 21.01\%, compared with 12.04\% for sentence-aligned gaze. SCoPE also achieves the highest pointing-game accuracy (PG)~\cite{zhang2018top} and AUROC, suggesting that its predicted gaze provides more spatially precise guidance for finding-relevant regions. For CT slice prioritization with XGLASS, SCoPE achieves the highest Hit@10~\cite{glockler2026xglass} of 58.19\% and lowest first-hit rank (FHR) of 22.71, indicating that relevant slices are identified more effectively and earlier in the ranked list. Although average recall at ten (AR@10) is slightly lower, Hit@10 and FHR better reflect XGLASS's primary objective of identifying a relevant slice early within a limited inspection budget~\cite{glockler2026xglass}.

\section{Discussion}

The downstream results suggest that phase-aware predicted gaze can provide more effective supervision than both sentence-aligned radiologist gaze and competing gaze predictors. We hypothesize that conventional sentence alignment provides coarse guidance by mixing exploratory, confirmatory, and potentially unrelated fixations, whereas SCoPE explicitly models these viewing behaviors and guides confirmation toward finding-specific evidence. This may explain the stronger localization gains, where precise spatial guidance is particularly important. The MedGrounder-only comparison further suggests that evidence localization alone does not capture the benefits of SCoPE's structured scanpaths, highlighting the potential value of combining exploratory viewing with focused evidence inspection. Moreover, the oracle prior analysis indicates that more accurate evidence grounding could further improve gaze prediction. However, some limitations remain. EGG derives search and confirmation labels from fixation behavior and evidence-region contact rather than directly observed cognitive states. Fixation overlap may also underestimate visual evidence perceived through peripheral vision (Supp. Fig.~5). Finally, constructing EGG requires annotated abnormality regions, currently limiting the benchmark to REFLACX. Therefore future work could investigate extending phase-aware supervision to datasets such as EGD without such annotations.

\section{Conclusion}

We introduced SCoPE, a finding-conditioned gaze prediction framework that explicitly models exploratory search and evidence confirmation. To enable phase-aware learning, we constructed EGG, an evidence-grounded gaze benchmark derived from REFLACX that provides finding-specific scanpaths with search and confirmation labels. Trained on EGG, SCoPE achieves state-of-the-art scanpath prediction performance, improving both scanpath similarity and diagnostic evidence coverage. Beyond gaze prediction, SCoPE's predicted gaze outperforms recorded radiologist gaze and competing gaze predictors as guidance on downstream medical image analysis tasks, demonstrating its effectiveness as task-specific supervision. In doing so, SCoPE offers a promising approach to extending gaze-guided medical image analysis to datasets without recorded eye tracking.

\section*{LLM Usage Statement}

In this work, we used OpenAI's GPT-6.1 Sol for targeted
coding assistance, debugging, and feedback on experimental
design and implementation details. Generative AI was not
used to develop core research ideas, formulate
hypotheses, or create data. Additionally, OpenAI's GPT-6.1 Sol and Anthropic's Claude Opus 5.5 assisted with refining parts of the manuscript, improving clarity and readability, checking and formatting
tables, developing plotting utilities, and debugging
LaTeX compilation. All AI-assisted work was reviewed
by the authors: code suggestions were manually inspected
and tested and AI-suggested interpretations were checked against
the results. The authors take full responsibility for
the final content of this work, including text, code,
and artifacts developed with AI assistance.

\section*{Acknowledgments}
This work was funded by the Deutsche Forschungsgemeinschaft (DFG, German Research Foundation) -- GRK~3012 -- 520750254 (\url{https://kemai.uni-ulm.de/}).
We acknowledge the EuroHPC Joint Undertaking for awarding this project access to the EuroHPC supercomputer LEONARDO, hosted by CINECA (Italy) and the LEONARDO consortium through an EuroHPC Development Access call.

\fi
{
    \small
    \bibliographystyle{ieeenat_fullname}
    \bibliography{main}

@String(CVPR= {IEEE Conf. Comput. Vis. Pattern Recog.})

@String(ICCV= {Int. Conf. Comput. Vis.})

@String(ECCV= {Eur. Conf. Comput. Vis.})

@String(AAAI = {AAAI})

@article{wu2019eye,
  title={Eye movements in medical image perception: a selective review of past, present and future},
  author={Wu, Chia-Chien and Wolfe, Jeremy M},
  journal={Vision},
  volume={3},
  number={2},
  pages={32},
  year={2019},
  publisher={MDPI}
}

@article{brunye2019review,
  title={A review of eye tracking for understanding and improving diagnostic interpretation},
  author={Bruny{\'e}, Tad T and Drew, Trafton and Weaver, Donald L and Elmore, Joann G},
  journal={Cognitive research: principles and implications},
  volume={4},
  number={1},
  pages={7},
  year={2019},
  publisher={Springer}
}

@article{hooge2025fundamentals,
  title={The fundamentals of eye tracking part 2: From research question to operationalization},
  author={Hooge, Ignace TC and Nuthmann, Antje and Nystr{\"o}m, Marcus and Niehorster, Diederick C and Holleman, Gijs A and Andersson, Richard and Hessels, Roy S},
  journal={Behavior Research Methods},
  volume={57},
  number={2},
  pages={73},
  year={2025},
  publisher={Springer}
}

@article{griffin2000eyes,
  title={What the eyes say about speaking},
  author={Griffin, Zenzi M and Bock, Kathryn},
  journal={Psychological science},
  volume={11},
  number={4},
  pages={274--279},
  year={2000},
  publisher={SAGE Publications Sage CA: Los Angeles, CA}
}

@article{zhang2018top,
  title={Top-down neural attention by excitation backprop},
  author={Zhang, Jianming and Bargal, Sarah Adel and Lin, Zhe and Brandt, Jonathan and Shen, Xiaohui and Sclaroff, Stan},
  journal={International Journal of Computer Vision},
  volume={126},
  number={10},
  pages={1084--1102},
  year={2018},
  publisher={Springer}
}

@article{ma2024eye,
  title={Eye-gaze guided multi-modal alignment for medical representation learning},
  author={Ma, Chong and Jiang, Hanqi and Chen, Wenting and Li, Yiwei and Wu, Zihao and Yu, Xiaowei and Liu, Zhengliang and Guo, Lei and Zhu, Dajiang and Zhang, Tuo and others},
  journal={Advances in Neural Information Processing Systems},
  volume={37},
  pages={6126--6153},
  year={2024}
}

@article{glockler2026xglass,
  title={XGLASS: X-Ray, Gaze and Language Assisted Slice Sequencing for CT Volumes},
  author={Gl{\"o}ckler, Michael and Ropinski, Timo},
  journal={arXiv preprint arXiv:2610.26255},
  year={2026}
}

@inproceedings{salvucci2000identifying,
  title={Identifying fixations and saccades in eye-tracking protocols},
  author={Salvucci, Dario D and Goldberg, Joseph H},
  booktitle={Proceedings of the 2000 symposium on Eye tracking research \& applications},
  pages={71--78},
  year={2000}
}

@inproceedings{jarodzka2010vector,
  title={A vector-based, multidimensional scanpath similarity measure},
  author={Jarodzka, Halszka and Holmqvist, Kenneth and Nystr{\"o}m, Marcus},
  booktitle={Proceedings of the 2010 symposium on eye-tracking research \& applications},
  pages={211--218},
  year={2010}
}

@article{bylinskii2018different,
  title={What do different evaluation metrics tell us about saliency models?},
  author={Bylinskii, Zoya and Judd, Tilke and Oliva, Aude and Torralba, Antonio and Durand, Fr{\'e}do},
  journal={IEEE transactions on pattern analysis and machine intelligence},
  volume={41},
  number={3},
  pages={740--757},
  year={2018},
  publisher={IEEE}
}

@article{le2013methods,
  title={Methods for comparing scanpaths and saliency maps: strengths and weaknesses},
  author={Le Meur, Olivier and Baccino, Thierry},
  journal={Behavior research methods},
  volume={45},
  number={1},
  pages={251--266},
  year={2013},
  publisher={Springer}
}

@article{bigolin2023localization,
  title={Localization supervision of chest x-ray classifiers using label-specific eye-tracking annotation},
  author={Bigolin Lanfredi, Ricardo and Schroeder, Joyce D and Tasdizen, Tolga},
  journal={Frontiers in radiology},
  volume={3},
  pages={1088068},
  year={2023},
  publisher={Frontiers Media SA}
}

@article{kundel1989searching,
  title={Searching for lung nodules: visual dwell indicates locations of false-positive and false-negative decisions},
  author={Kundel, Harold L and Nodine, Calvin F and Krupinski, Elizabeth A},
  journal={Investigative radiology},
  volume={24},
  number={6},
  pages={472--478},
  year={1989}
}

@article{dewhurst2012depends,
  title={It depends on how you look at it: Scanpath comparison in multiple dimensions with MultiMatch, a vector-based approach},
  author={Dewhurst, Richard and Nystr{\"o}m, Marcus and Jarodzka, Halszka and Foulsham, Tom and Johansson, Roger and Holmqvist, Kenneth},
  journal={Behavior research methods},
  volume={44},
  number={4},
  pages={1079--1100},
  year={2012},
  publisher={Springer}
}

@inproceedings{wolf2025your,
  title={Your other left! vision-language models fail to identify relative positions in medical images},
  author={Wolf, Daniel and Hillenhagen, Heiko and Taskin, Billurvan and B{\"a}uerle, Alex and Beer, Meinrad and G{\"o}tz, Michael and Ropinski, Timo},
  booktitle={International Conference on Medical Image Computing and Computer-Assisted Intervention},
  pages={691--701},
  year={2025},
  organization={Springer}
}

@article{kundel1978visual,
  title={Visual scanning, pattern recognition and decision-making in pulmonary nodule detection},
  author={Kundel, Harold L and Nodine, Calvin F and Carmody, Dennis},
  journal={Investigative radiology},
  volume={13},
  number={3},
  pages={175--181},
  year={1978}
}

@article{karargyris2021creation,
  title={Creation and validation of a chest X-ray dataset with eye-tracking and report dictation for AI development},
  author={Karargyris, Alexandros and Kashyap, Satyananda and Lourentzou, Ismini and Wu, Joy T and Sharma, Arjun and Tong, Matthew and Abedin, Shafiq and Beymer, David and Mukherjee, Vandana and Krupinski, Elizabeth A and others},
  journal={Scientific Data},
  volume={8},
  number={1},
  pages={1--18},
  year={2021},
  publisher={Nature Publishing Group}
}

@article{zhang2026generalised,
  title={Generalised Medical Phrase Grounding},
  author={Zhang, Wenjian and Chandra, Shekhar S and Nicolson, Aaron},
  journal={IEEE Transactions on Medical Imaging},
  year={2026},
  publisher={IEEE}
}

@inproceedings{huang2021gloria,
  title={Gloria: A multimodal global-local representation learning framework for label-efficient medical image recognition},
  author={Huang, Shih-Cheng and Shen, Liyue and Lungren, Matthew P and Yeung, Serena},
  booktitle={2021 IEEE/CVF International Conference on Computer Vision (ICCV)},
  pages={3922--3931},
  year={2021},
  organization={IEEE}
}

@article{baharoon2026rexgroundingct,
  title={Rexgroundingct: A 3d chest ct dataset for segmentation of findings from free-text reports},
  author={Baharoon, Mohammed and Luo, Luyang and Moritz, Michael and Kumar, Abhinav and Kim, Sung Eun and Zhang, Xiaoman and Zhu, Miao and Alabbad, Mahmoud H and Alhazmi, Maha S and Mistry, Neel P and others},
  journal={NEJM AI},
  volume={3},
  number={7},
  pages={AIdbp2501220},
  year={2026},
  publisher={Massachusetts Medical Society}
}

@inproceedings{irvin2019chexpert,
  title={Chexpert: A large chest radiograph dataset with uncertainty labels and expert comparison},
  author={Irvin, Jeremy and Rajpurkar, Pranav and Ko, Michael and Yu, Yifan and Ciurea-Ilcus, Silviana and Chute, Chris and Marklund, Henrik and Haghgoo, Behzad and Ball, Robyn and Shpanskaya, Katie and others},
  booktitle={Proceedings of the AAAI conference on artificial intelligence},
  volume={33},
  number={01},
  pages={590--597},
  year={2019}
}

@book{holmqvist2011eye,
  title={Eye tracking: A comprehensive guide to methods and measures},
  author={Holmqvist, Kenneth and Nystr{\"o}m, Marcus and Andersson, Richard and Dewhurst, Richard and Halszka, Jarodzka and Van de Weijer, Joost},
  year={2011},
  publisher={Oxford university press}
}

@inproceedings{law2018cornernet,
  title={Cornernet: Detecting objects as paired keypoints},
  author={Law, Hei and Deng, Jia},
  booktitle={Proceedings of the European conference on computer vision (ECCV)},
  pages={734--750},
  year={2018}
}

@inproceedings{lin2017focal,
  title={Focal loss for dense object detection},
  author={Lin, Tsung-Yi and Goyal, Priya and Girshick, Ross and He, Kaiming and Doll{\'a}r, Piotr},
  booktitle={Proceedings of the IEEE international conference on computer vision},
  pages={2980--2988},
  year={2017}
}

@article{over2007coarse,
  title={Coarse-to-fine eye movement strategy in visual search},
  author={Over, E. A. B. and Hooge, I. T. C. and Vlaskamp, B. N. S. and Erkelens, C. J.},
  journal={Vision research},
  volume={47},
  number={17},
  pages={2272--2280},
  year={2007},
  publisher={Elsevier}
}

@article{rubin2015characterizing,
  title={Characterizing search, recognition, and decision in the detection of lung nodules on CT scans: elucidation with eye tracking},
  author={Rubin, Geoffrey D and Roos, Justus E and Tall, Martin and Harrawood, Brian and Bag, Sukantadev and Ly, Donald L and Seaman, Danielle M and Hurwitz, Lynne M and Napel, Sandy and Roy Choudhury, Kingshuk},
  journal={Radiology},
  volume={274},
  number={1},
  pages={276--286},
  year={2015},
  publisher={Radiological Society of North America}
}

@article{van2017visual,
  title={How visual search relates to visual diagnostic performance: a narrative systematic review of eye-tracking research in radiology},
  author={Van der Gijp, A and Ravesloot, CJ and Jarodzka, H and Van der Schaaf, MF and Van der Schaaf, IC and van Schaik, Jan PJ and Ten Cate, Th J},
  journal={Advances in Health Sciences Education},
  volume={22},
  number={3},
  pages={765--787},
  year={2017},
  publisher={Springer}
}

@article{chen2021attention,
  title={Attention in reasoning: Dataset, analysis, and modeling},
  author={Chen, Shi and Jiang, Ming and Yang, Jinhui and Zhao, Qi},
  journal={IEEE Transactions on Pattern Analysis and Machine Intelligence},
  volume={44},
  number={11},
  pages={7310--7326},
  year={2021},
  publisher={IEEE}
}

@article{zanca2025contrastive,
  title={Contrastive language-image pretrained models are zero-shot human scanpath predictors},
  author={Zanca, Dario and Zugarini, Andrea and Dietz, Simon and Altstidl, Thomas R and Ndjeuha, Mark A Turban and Chakraborty, Moumita and Jami, Naga Venkata Sai Jitin and Schwinn, Leo and Eskofier, Bjoern M},
  journal={IEEE Transactions on Artificial Intelligence},
  year={2025},
  publisher={IEEE}
}

@inproceedings{fang2024oat,
  title={Oat: Object-level attention transformer for gaze scanpath prediction},
  author={Fang, Yini and Yu, Jingling and Zhang, Haozheng and van der Lans, Ralf and Shi, Bertram},
  booktitle={European Conference on Computer Vision},
  pages={366--382},
  year={2024},
  organization={Springer}
}

@inproceedings{mondal2023gazeformer,
  title={Gazeformer: Scalable, effective and fast prediction of goal-directed human attention},
  author={Mondal, Sounak and Yang, Zhibo and Ahn, Seoyoung and Samaras, Dimitris and Zelinsky, Gregory and Hoai, Minh},
  booktitle={Proceedings of the IEEE/CVF conference on computer vision and pattern recognition},
  pages={1441--1450},
  year={2023}
}

@article{cristino2010scanmatch,
  title={ScanMatch: A novel method for comparing fixation sequences},
  author={Cristino, Filipe and Math{\^o}t, Sebastiaan and Theeuwes, Jan and Gilchrist, Iain D},
  journal={Behavior research methods},
  volume={42},
  number={3},
  pages={692--700},
  year={2010},
  publisher={Springer}
}

@article{wagner1974string,
  title={The string-to-string correction problem},
  author={Wagner, Robert A and Fischer, Michael J},
  journal={Journal of the ACM (JACM)},
  volume={21},
  number={1},
  pages={168--173},
  year={1974},
  publisher={ACM, New York, NY, USA}
}

@inproceedings{wang2011simulating,
  title={Simulating human saccadic scanpaths on natural images},
  author={Wang, Wei and Chen, Cheng and Wang, Yizhou and Jiang, Tingting and Fang, Fang and Yao, Yuan},
  booktitle={CVPR 2011},
  pages={441--448},
  year={2011},
  organization={IEEE}
}

@article{zhu2020deformable,
  title={Deformable detr: Deformable transformers for end-to-end object detection},
  author={Zhu, Xizhou and Su, Weijie and Lu, Lewei and Li, Bin and Wang, Xiaogang and Dai, Jifeng},
  journal={arXiv preprint arXiv:2010.04159},
  year={2020}
}

@article{klein1999inhibition,
  title={Inhibition of return is a foraging facilitator in visual search},
  author={Klein, Raymond M and MacInnes, W Joseph},
  journal={Psychological science},
  volume={10},
  number={4},
  pages={346--352},
  year={1999},
  publisher={SAGE Publications, Sage CA: Los Angeles, CA}
}

@inproceedings{yang2024unifying,
  title={Unifying top-down and bottom-up scanpath prediction using transformers},
  author={Yang, Zhibo and Mondal, Sounak and Ahn, Seoyoung and Xue, Ruoyu and Zelinsky, Gregory and Hoai, Minh and Samaras, Dimitris},
  booktitle={Proceedings of the IEEE/CVF Conference on Computer Vision and Pattern Recognition},
  pages={1683--1693},
  year={2024}
}

@article{blignaut2009fixation,
  title={Fixation identification: The optimum threshold for a dispersion algorithm},
  author={Blignaut, Pieter},
  journal={Attention, Perception, \& Psychophysics},
  volume={71},
  number={4},
  pages={881--895},
  year={2009},
  publisher={Springer}
}

@inproceedings{karessli2017gaze,
  title={Gaze embeddings for zero-shot image classification},
  author={Karessli, Nour and Akata, Zeynep and Schiele, Bernt and Bulling, Andreas},
  booktitle={2017 IEEE Conference on Computer Vision and Pattern Recognition (CVPR)},
  pages={6412--6421},
  year={2017},
  organization={IEEE}
}

@inproceedings{papadopoulos2014training,
  title={Training object class detectors from eye tracking data},
  author={Papadopoulos, Dim P and Clarke, Alasdair DF and Keller, Frank and Ferrari, Vittorio},
  booktitle={European conference on computer vision},
  pages={361--376},
  year={2014},
  organization={Springer}
}

@inproceedings{takmaz2020generating,
  title={Generating image descriptions via sequential cross-modal alignment guided by human gaze},
  author={Takmaz, Ece and Pezzelle, Sandro and Beinborn, Lisa and Fern{\'a}ndez, Raquel},
  booktitle={Proceedings of the 2020 Conference on Empirical Methods in Natural Language Processing (EMNLP)},
  pages={4664--4677},
  year={2020}
}

@article{zhang2023biomedclip,
  title={Biomedclip: a multimodal biomedical foundation model pretrained from fifteen million scientific image-text pairs},
  author={Zhang, Sheng and Xu, Yanbo and Usuyama, Naoto and Xu, Hanwen and Bagga, Jaspreet and Tinn, Robert and Preston, Sam and Rao, Rajesh and Wei, Mu and Valluri, Naveen and others},
  journal={arXiv preprint arXiv:2303.00915},
  year={2023}
}

@inproceedings{assens2018pathgan,
  title={PathGAN: Visual scanpath prediction with generative adversarial networks},
  author={Assens, Marc and Giro-i-Nieto, Xavier and McGuinness, Kevin and O'Connor, Noel E},
  booktitle={Proceedings of the European Conference on Computer Vision (ECCV) Workshops},
  pages={0--0},
  year={2018}
}

@inproceedings{pham2025interpreting,
  title={Interpreting Radiologist's Intention from Eye Movements in Chest X-ray Diagnosis},
  author={Pham, Trong-Thang and Nguyen, Anh and Deng, Zhigang and Wu, Carol C and Nguyen, Hien and Le, Ngan},
  booktitle={Proceedings of the 33rd ACM International Conference on Multimedia},
  pages={257--266},
  year={2025}
}

@inproceedings{sood2021vqa,
  title={VQA-MHUG: A gaze dataset to study multimodal neural attention in visual question answering},
  author={Sood, Ekta and K{\"o}gel, Fabian and Strohm, Florian and Dhar, Prajit and Bulling, Andreas},
  booktitle={Proceedings of the 25th Conference on Computational Natural Language Learning},
  pages={27--43},
  year={2021}
}

@article{awasthi2025modeling,
  title={Modeling radiologists’ cognitive processes using a digital gaze twin to enhance radiology training},
  author={Awasthi, Akash and Vu, Anh Mai and Le, Ngan and Deng, Zhigang and Maulik, Supratik and Agrawal, Rishi and Wu, Carol C and Van Nguyen, Hien},
  journal={Scientific reports},
  volume={15},
  number={1},
  pages={13685},
  year={2025},
  publisher={Nature Publishing Group UK London}
}

@inproceedings{yang2020predicting,
  title={Predicting goal-directed human attention using inverse reinforcement learning},
  author={Yang, Zhibo and Huang, Lihan and Chen, Yupei and Wei, Zijun and Ahn, Seoyoung and Zelinsky, Gregory and Samaras, Dimitris and Hoai, Minh},
  booktitle={Proceedings of the IEEE/CVF conference on computer vision and pattern recognition},
  pages={193--202},
  year={2020}
}

@article{mello2006problem,
  title={The problem of image interpretation in mammography: effects of lesion conspicuity on the visual search strategy of radiologists},
  author={Mello-Thoms, C},
  journal={The British Journal of Radiology},
  volume={79},
  number={special\_issue\_2},
  pages={S111--S116},
  year={2006},
  publisher={British Institute of Radiology}
}

@article{malcolm2009effects,
  title={The effects of target template specificity on visual search in real-world scenes: Evidence from eye movements},
  author={Malcolm, George L and Henderson, John M},
  journal={Journal of Vision},
  volume={9},
  number={11},
  pages={8--8},
  year={2009},
  publisher={The Association for Research in Vision and Ophthalmology}
}

@article{kundel1975interpreting,
  title={Interpreting chest radiographs without visual search},
  author={Kundel, Harold L and Nodine, Calvin F},
  journal={Radiology},
  volume={116},
  number={3},
  pages={527--532},
  year={1975},
  publisher={The Radiological Society of North America}
}

@inproceedings{pham2025gazesearch,
  title={Gazesearch: radiology findings search benchmark},
  author={Pham, Trong Thang and Nguyen, Tien-Phat and Ikebe, Yuki and Awasthi, Akash and Deng, Zhigang and Wu, Carol C and Nguyen, Hien and Le, Ngan},
  booktitle={2025 IEEE/CVF Winter Conference on Applications of Computer Vision (WACV)},
  pages={96--106},
  year={2025},
  organization={IEEE}
}

@article{bigolin2022reflacx,
  title={REFLACX, a dataset of reports and eye-tracking data for localization of abnormalities in chest x-rays},
  author={Bigolin Lanfredi, Ricardo and Zhang, Mingyuan and Auffermann, William F and Chan, Jessica and Duong, Phuong-Anh T and Srikumar, Vivek and Drew, Trafton and Schroeder, Joyce D and Tasdizen, Tolga},
  journal={Scientific data},
  volume={9},
  number={1},
  pages={350},
  year={2022},
  publisher={Nature Publishing Group UK London}
}
}

\clearpage
\setcounter{page}{1}
\maketitlesupplementary

\setcounter{figure}{4}
\setcounter{table}{5}
\setcounter{equation}{5}

\appendix

% \newcommand{\mstd}[3][]{%
%   \begingroup
%   \def\sdstyle{#1}%
%   \def\underlinestyle{\underline}%
%   \ifx\sdstyle\underlinestyle
%     \def\sdstyle{}%
%   \fi
%   \ensuremath{%
%     #1{#2}\,%
%     {\color{black!65}\scriptstyle \pm \sdstyle{#3}}%
%   }%
%   \endgroup
% }

% Requires \usepackage{xcolor}
\providecommand{\gci}{}
\renewcommand{\gci}[4][]{%
  $\begin{array}{@{}c@{}}
    #1{#2}\\[-2pt]
    \textcolor{black!55}{\scriptstyle #1{[#3,#4]}}
  \end{array}$}

\section{EGG Extraction Details}
\label{sec:supp_scanpath_extraction}

EGG converts each REFLACX reading into finding-specific
scanpaths with search and confirmation labels. Starting from
the findings and evidence ellipses matched in main paper
Sec.~4.1, we first align gaze to each finding sentence and
detect fixations (\cref{sec:gazewindow}). We then score each fixation by
its relevance as a search or confirmatory fixation
(\cref{sec:relevance}). The earliest retained fixation on the annotated evidence defines the
evidence pivot, which separates the two phases, and we greedily select seven fixations around it
(\cref{sec:pivot}). Finally, we discuss evidence coverage and
peripheral viewing (\cref{sec:peripheral}) and validate the pivot as a phase boundary
(\cref{sec:supp_egg_pivot_behavior}). We conclude with benchmark
statistics (\cref{sec:supp_egg_statistics}) and a per-finding
comparison with GazeSearch (\cref{sec:supp_egg_per_finding}). Extraction operates in the
original REFLACX image coordinates; the selected scanpaths
are then rescaled to the $224\times224$ input used by SCoPE
and all downstream tasks. 

\subsection{Gaze Window and Fixation Detection}
\label{sec:gazewindow}
For a finding sentence spanning $[t_{\mathrm{start}},t_{\mathrm{end}}]$, following XGLASS~\cite{glockler2026xglass}, we extract gaze samples from $[t_{\mathrm{start}}-2\,\mathrm{s},t_{\mathrm{end}}]$. We detect fixations with I-DT~\cite{salvucci2000identifying} using a minimum duration of $120$\,ms. For each window, we compute the median gaze position coordinate-wise and let $m$ be the median Euclidean distance of the gaze samples from that position. The dispersion threshold is $\min(120,\max(35,0.9m))$ pixels. I-DT measures dispersion as the sum of the horizontal and vertical coordinate ranges. We compute fixation locations as sample-duration-weighted centroids and merge consecutive fixations within $76$ pixels, using a duration-weighted location and summing their durations. If the initial window yields fixations but the subsequent selection fails, we repeat detection and selection with a $3$\,s pre-speech buffer. Of the $2{,}999$ retained records, $792$ use this fallback.

\subsection{Phase-Specific Relevance}
\label{sec:relevance}
Let $u_i$ and $d_i$ denote the location and duration of fixation
$i$ in the ordered sequence after merging. We compute a local
density score by summing the durations of neighboring fixations,
with weights that decrease linearly with distance:
\begin{equation}
\widetilde{\rho}_i =
\sum_j \max(d_j,0.05\,\mathrm{s})
\left[1-\frac{\|u_i-u_j\|_2}{152\,\mathrm{px}}\right]_+ ,
\end{equation}
where $[a]_+=\max(a,0)$ and the sum includes fixation $i$. We
independently min--max normalize $\widetilde{\rho}_i$ and the
floored durations $\max(d_i,0.05\,\mathrm{s})$ within the window
to obtain $\bar{\rho}_i$ and $\bar{d}_i$. A constant input maps to
one for all fixations. Given the set $\mathcal{A}$ of already selected fixation indices,
we penalize spatial redundancy with a Gaussian kernel of scale $r$:
\begin{equation}
G_r(i,\mathcal{A}) =
\sum_{j\in\mathcal{A}}
\exp\left(-\frac{\|u_i-u_j\|_2^2}{2r^2}\right).
\end{equation}
The search and confirmatory relevance scores are
\begin{align}
R_{\mathrm{s}}(i,\mathcal{A}) &=
0.70\bar{\rho}_i + 0.30(1-\bar{d}_i) - 1.2\,G_{152}(i,\mathcal{A}),\\
R_{\mathrm{c}}(i,\mathcal{A}) &=
0.45\bar{\rho}_i + 0.55\bar{d}_i + 0.35 - 0.8\,G_{76}(i,\mathcal{A}).
\end{align}
The scales of $152$ and $76$\,px correspond to roughly $2^\circ$
and $1^\circ$ of visual angle. Drawing on
coarse-to-fine visual search and prior scanpath construction, we
use the broader scale to encourage spatial coverage during
search~\cite{over2007coarse,pham2025gazesearch}. For confirmation,
we favor longer fixations as a cue for closer
inspection~\cite{kundel1989searching} and add a $0.35$ bonus to
each eligible in-AOI candidate. The relevance weights were set
after qualitatively inspecting a subset of training scanpaths to assess
whether the selected fixations captured spatially distributed
search and focused inspection of the annotated evidence.

% \subsection{Evidence pivot and greedy selection.}
% We require at least one fixation inside a matched abnormality ellipse. Starting with an empty $\mathcal{A}$, we process each visited ellipse in turn and add the fixation inside it that maximizes $R_{\mathrm{c}}(i,\mathcal{A})$, breaking ties in favor of the earlier fixation. A fixation shared by overlapping ellipses is counted once. The earliest retained fixation defines the evidence pivot $i_\star$. Search candidates lie outside all matched ellipses and precede $i_\star$. Confirmatory candidates lie inside a matched ellipse and occur after $i_\star$, including the pivot.

% \noindent We fill the remaining slots by repeatedly selecting the unselected eligible fixation with the highest score
% \begin{equation}
% S(i,\mathcal{A}) =
% R_{z_i}(i,\mathcal{A})
% + 0.5\bigl(n_{\bar z_i}-n_{z_i}\bigr)
% - 0.01|i-i_\star|,
% \end{equation}
% where $z_i\in\{\mathrm{s},\mathrm{c}\}$ is the candidate's phase, $\bar z_i$ is the other phase, and $n_z$ counts selected fixations of phase $z$. The proximity term uses fixation indices, so it penalizes the number of steps from the pivot. We update $\mathcal{A}$ and the phase counts after each selection. We retain records for which this procedure yields exactly seven fixations and return them in their original temporal order. \Cref{fig:supp_egg_extraction} illustrates the extraction process for three findings, from sentence-aligned gaze to the final seven-fixation scanpath.

\begin{figure*}[t]
    \centering
    \includegraphics[width=\textwidth]{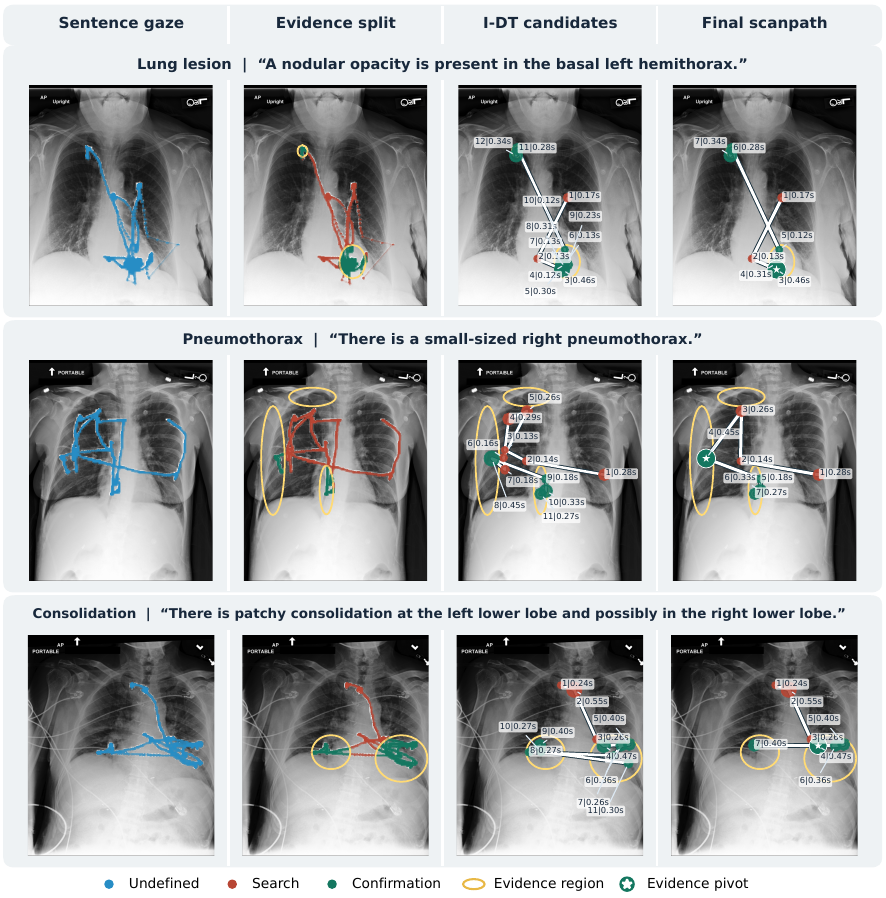}
    \caption{\textbf{Phase-aware scanpath extraction in EGG.}
    Each row shows sentence-aligned gaze, its spatial split by the
    matched evidence ellipses, the eligible I-DT candidates, and the
    final seven-fixation scanpath. Labels give the fixation index and
    dwell duration in seconds. The white star marks the evidence pivot.}
    \label{fig:supp_egg_extraction}
\end{figure*}

\subsection{Evidence Pivot and Greedy Selection}
\label{sec:pivot}
Following the use of the first target fixation to separate
scanning from verification~\cite{malcolm2009effects}, we split
each scanpath at its first contact with the annotated evidence,
the evidence pivot. Additionally, a finding-specific scanpath requires evidence
contact, since without a fixation on the annotated evidence, the gaze
window provides no direct indication that the finding was
inspected. We therefore require at least one fixation inside a
matched abnormality ellipse. Starting with an empty
$\mathcal{A}$, we process each
visited ellipse in turn and add the fixation inside it that
maximizes $R_{\mathrm{c}}(i,\mathcal{A})$, breaking ties in favor
of the earlier fixation. A fixation shared by overlapping ellipses
is counted once. The earliest retained fixation defines the
evidence pivot $i_\star$. Search
candidates lie outside all matched ellipses and precede $i_\star$.
Confirmatory candidates lie inside a matched ellipse and occur
after $i_\star$, including the pivot. We fill the remaining slots by repeatedly selecting the
unselected eligible fixation with the highest score
\begin{equation}
J(i,\mathcal{A}) =
R_{z_i}(i,\mathcal{A})
+ 0.5\bigl(n_{1-z_i}-n_{z_i}\bigr)
- 0.01|i-i_\star|,
\end{equation}
where $z_i\in\{0,1\}$ is the candidate's phase (0: search,
1: confirmation), $R_0\equiv R_{\mathrm{s}}$,
$R_1\equiv R_{\mathrm{c}}$, and $n_z$ counts selected fixations
of phase $z$. The proximity term~\cite{mello2006problem} uses
fixation indices, so it penalizes the number of steps from the
pivot. We update $\mathcal{A}$ and the phase counts after each
selection. We retain records for which this procedure yields
exactly seven fixations and return them in their original
temporal order. \Cref{fig:supp_egg_extraction} illustrates the
extraction process for three findings, from sentence-aligned gaze
to the final scanpath.

\subsection{Evidence Coverage and Peripheral Viewing}
\label{sec:peripheral}
In the pneumothorax example in \Cref{fig:supp_egg_extraction}, the
final scanpath reaches two of the three annotated ellipses. It also
retains a $0.26$\,s fixation just outside the upper ellipse. Under
the EGG definition, this fixation counts as search because it does
not touch the evidence, although the radiologist may have perceived
the nearby abnormality through peripheral vision. Such cases are
rare: $129$ of the $2{,}999$ EGG records ($4.3\%$) contain a matched
ellipse without a selected fixation, corresponding to $136$ of
$4{,}372$ ellipses ($3.1\%$). They are the reason why evidence-region
recall remains below $100\%$ (main paper Table~1). For $47$ of these
$136$ ellipses, a selected fixation lies within about $1^\circ$
($8$\,px) of the ellipse. Future work could therefore model peripheral visibility to identify
additional fixations that contributed to recognizing a finding and
further improve the evidence grounding of EGG.

% \subsection{Evidence coverage and peripheral viewing.}
% In the pneumothorax example in \Cref{fig:supp_egg_extraction}, the
% final scanpath reaches two of the three annotated ellipses. It also
% retains a $0.26$\,s fixation just outside the upper ellipse, showing
% that relevance-based selection can preserve nearby viewing even
% when it does not count as direct evidence contact. Peripheral vision
% may have contributed information about this region alongside direct
% inspection of the other two, although the scanpath alone cannot
% establish what the radiologist perceived. Abnormality ellipses
% provide more precise spatial grounding than the anatomical boxes
% used by GazeSearch~\cite{pham2025gazesearch}. Modeling peripheral
% visibility could help identify additional fixations that contributed
% to recognizing a finding.

\subsection{Validating the Evidence Pivot}
\label{sec:supp_egg_pivot_behavior}
Chest radiograph studies distinguish visual search from closer
inspection of candidate abnormalities~\cite{kundel1978visual,kundel1989searching}.
Coarse-to-fine visual search is also associated with longer fixations
and shorter eye movements as search progresses~\cite{over2007coarse}.
To evaluate whether the evidence pivot separates these viewing patterns
in the raw fixation sequence before EGG selection. We test all I-DT fixations before the pivot with
those from the pivot onward, regardless of ellipse/phase membership. We analyze 2,531 sentence-aligned windows from 1,055
patients with at least two unmerged fixations on either side of the
pivot span. Within each group, we compute mean dwell
time and mean step length, defined as the distance between
consecutive fixation centers, representing eye movements. If the pivot correctly separates exploratory
search from focused inspection, we would expect shorter dwell and
longer steps before the pivot.

\begin{figure}[h]
    \centering
    \includegraphics[width=\linewidth]{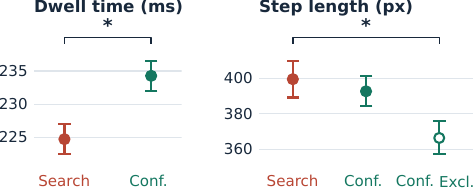}
\caption{\textbf{Fixation behavior around the evidence pivot.}
Means with 95\% patient-cluster bootstrap CIs. Conf.\ Excl.\ omits
bilateral findings. Stars mark paired
differences whose CI excludes zero; the step-length test compares both
phases within this restricted cohort.}
    \label{fig:supp_egg_pivot_profile}
\end{figure}

\noindent In \Cref{fig:supp_egg_pivot_profile}, mean dwell was $9.6$\,ms longer
from the pivot onward (paired 95\% patient-cluster bootstrap CI
$[7.2,11.9]$). Mean steps were $6.9$\,px shorter, with a CI spanning
zero ($[-16.3,2.2]$). When we look closer at our data, several findings such as pleural effusion, edema, atelectasis, and
consolidation, often appear bilaterally. Moving between their evidence regions on both sides of
the chest involves long gaze shifts during confirmation. We therefore evaluated the gaze shifts excluding bilateral findings. In the
remaining $1{,}567$ windows from $768$ patients, mean steps were
$13.3$\,px ($3.5\%$) shorter from the pivot onward
(CI $[-23.8,-2.8]$), whereas the excluded windows showed no
shortening ($+3.6$\,px, CI $[-13.9,21.1]$). These
differences are consistent with coarse-to-fine visual
search~\cite{over2007coarse} and support the use of the pivot as an
operational boundary between search and confirmation.

\subsection{Benchmark Statistics}
\label{sec:supp_egg_statistics}
The patient-disjoint EGG splits contain $1{,}967$/$343$/$689$ records
from $1{,}041$/$23$/$99$ patients and $1{,}113$/$99$/$205$ images
(train/validation/test), covering twelve findings with on average
$2.1$ records per image and $1.4$ matched evidence ellipses per
record. Fixations last $0.36$\,s on average ($2.5$\,s per scanpath),
and saccades span $49$\,px on the $224\times224$ canvas. A scanpath
contains on average $2.6$ search and $4.4$ confirmatory fixations.

\subsection{Per-Finding Evidence Alignment}
\label{sec:supp_egg_per_finding}
We compare EGG with GazeSearch~\cite{pham2025gazesearch}, which
extracts finding-specific scanpaths using anatomical bounding boxes,
on the $1{,}137$ image--finding pairs shared by both benchmarks.
A finding-specific scanpath should inspect the evidence of the queried
finding. We therefore use three standard area-of-interest
measures~\cite{holmqvist2011eye}: the fraction of fixations inside the
evidence AOIs, the fraction of dwell time inside them, and ERR, the
fraction of annotated evidence regions that receive at least one
fixation. The first two measure how much of the scanpath is spent on
the evidence, with dwell reflecting closer inspection and diagnostic
decisions~\cite{kundel1978visual,kundel1989searching}; ERR measures
whether all evidence regions of a finding are covered, which matters
for findings with multiple or bilateral regions.

\begin{table}[h]
\centering
\caption{\textbf{Evidence-AOI alignment per finding.} GazeSearch (GS)
vs.\ EGG on the $1{,}137$ shared image--finding pairs of main paper
Table~1 (\%). \emph{Other} combines enlarged cardiomediastinum,
fracture, pleural other, pneumonia, and pneumothorax.}
\label{tab:supp_egg_vs_gazesearch}
\small
\setlength{\tabcolsep}{4pt}
\begin{tabular}{lrcccccc}
\toprule
 & & \multicolumn{2}{c}{Fix.\ in AOI} & \multicolumn{2}{c}{ERR}
 & \multicolumn{2}{c}{Dwell in AOI} \\
\cmidrule(lr){3-4}\cmidrule(lr){5-6}\cmidrule(lr){7-8}
Finding & $n$ & GS & EGG & GS & EGG & GS & EGG \\
\midrule
Pleural effusion & 329 & 27.2 & \textbf{55.7} & 60.8 & \textbf{94.6} & 32.1 & \textbf{60.3} \\
Cardiomegaly     & 274 & 42.7 & \textbf{52.6} & 94.2 & \textbf{100.0} & 38.9 & \textbf{55.0} \\
Consolidation    & 174 & 32.3 & \textbf{67.1} & 71.3 & \textbf{96.3} & 38.0 & \textbf{72.4} \\
Atelectasis      & 156 & 27.9 & \textbf{62.5} & 68.1 & \textbf{97.4} & 32.2 & \textbf{68.6} \\
Edema            &  98 & 41.8 & \textbf{76.4} & 69.9 & \textbf{100.0} & 47.1 & \textbf{80.1} \\
Lung lesion      &  47 & 18.5 & \textbf{51.4} & 62.1 & \textbf{94.7} & 23.6 & \textbf{64.2} \\
Other            &  59 & 24.7 & \textbf{55.4} & 58.2 & \textbf{91.8} & 29.9 & \textbf{63.9} \\
\midrule
All              & 1{,}137 & 32.6 & \textbf{59.2} & 72.1 & \textbf{96.9} & 35.5 & \textbf{64.1} \\
\bottomrule
\end{tabular}
\end{table}

\noindent \Cref{tab:supp_egg_vs_gazesearch} breaks down main paper Table~1 by
finding. Since EGG uses the annotated ellipses during extraction, high
values are expected; the comparison mainly quantifies how often
extraction based on anatomical boxes misses the annotated evidence.
EGG achieves higher values on all three measures for every finding.
The gap is smallest for cardiomegaly, likely because the cardiac box
used by GazeSearch closely matches the annotated ellipse of the
enlarged cardiac silhouette, so GazeSearch already reaches $94.2\%$
ERR. For findings with more localized evidence, such as pleural
effusion, consolidation, and lung lesions, ERR differs by $25$ to $34$
percentage points.

\section{SCoPE Supervision and Training}
\label{sec:phase_supervision}

We train SCoPE on all prefixes of the EGG training scanpaths,
combining spatial, phase, coverage, duration, and termination
supervision. Each prefix is supervised with the annotated next
fixation: its location $u_t$, duration $d_t$, and phase
$z_t\in\{0,1\}$ (0: search, 1: confirmation; main paper Eq.~(1)).
We denote the set of these prefixes by $\mathcal{T}_{\mathrm{fix}}$
and its search and confirmatory subsets by $\mathcal{T}_{s}$ and
$\mathcal{T}_{c}$. For termination, $\mathcal{T}$ additionally
includes the completed scanpaths. All pixel values refer to the
$224\times224$ model input, where $1^\circ$ of visual angle is
about 8\,px.

% \subsection{Spatial supervision.}
% We supervise the fused prediction and both specialized
% heads against Gaussian target maps $Y_t$ centered at the
% annotated next fixation:
% \begin{equation}
%     \mathcal{L}_{b}
%     =
%     \frac{1}{|\mathcal{T}_{b}|}
%     \sum_{t\in\mathcal{T}_{b}}
%     \ell_{\mathrm{focal}}(Q_t^{b},Y_t),
%     \quad b\in\{\mathrm{fix},s,c\}.
% \end{equation}
% Here, $Q_t^{b}$ denotes the corresponding sigmoid-activated
% training map resized to image resolution.
% $\mathcal{T}_{\mathrm{fix}}$ contains all valid
% next-fixation targets, while $\mathcal{T}_{s}$ and
% $\mathcal{T}_{c}$ contain only search and confirmatory
% targets, respectively.

\subsection{Spatial Supervision}
We supervise the fused prediction and both specialized heads
with a Gaussian target map $Y_t$ centered at the annotated next
fixation (standard deviation 16\,px, ${\approx}2^\circ$; peak
value one):
\begin{equation}
    \mathcal{L}_{b}
    =
    \frac{1}{|\mathcal{T}_{b}|}
    \sum_{t\in\mathcal{T}_{b}}
    \ell_{\mathrm{focal}}(Q_t^{b},Y_t),
    \quad b\in\{\mathrm{fix},s,c\}.
\end{equation}
Here, $Q_t^{\mathrm{fix}}=P_t$ is the fused map (main paper
Eq.~(5)), and $Q_t^{s}=U(\sigma(S_t))$ and $Q_t^{c}=U(\sigma(C_t))$
are the resized search and confirmatory maps. For
$\ell_{\mathrm{focal}}$, we use the penalty-reduced dense focal
loss of CornerNet~\cite{lin2017focal, law2018cornernet} with
exponents 1 and 4, normalized by the number of targets.

% \subsection{Phase and termination supervision.}
% Binary cross-entropy supervises the confirmation probability
% $p_t$ and termination output $\tau_t$:
% \begin{equation}
% \begin{aligned}
%     \mathcal{L}_{\mathrm{phase}}
%     &= \mathbb{E}_{t\in\mathcal{T}_{\mathrm{fix}}}
%        [\operatorname{BCE}(p_t,z_t)],\\
%     \mathcal{L}_{\mathrm{stop}}
%     &= \mathbb{E}_{t}
%        [\operatorname{BCE}_{w}(\tau_t,a_t)],
% \end{aligned}
% \end{equation}
% where $z_t$ is the annotated phase and $a_t$ indicates
% termination. The termination loss is class-weighted and
% also includes completed scanpath prefixes.

\subsection{Phase and Termination Supervision}
Binary cross-entropy supervises the confirmation probability
$p_t$ and the termination probability $\tau_t$:
\begin{equation}
\begin{aligned}
    \mathcal{L}_{\mathrm{phase}}
    &= \mathbb{E}_{t\in\mathcal{T}_{\mathrm{fix}}}
       [\operatorname{BCE}(p_t,z_t)],\\
    \mathcal{L}_{\mathrm{stop}}
    &= \mathbb{E}_{t\in\mathcal{T}}
       [\operatorname{BCE}_{w}(\tau_t,a_t)],
\end{aligned}
\end{equation}
where $a_t=1$ for completed scanpaths and $a_t=0$ otherwise.
$\operatorname{BCE}_{w}$ weights the positive class by $w=7$,
the ratio of non-terminal to terminal prefixes for
seven-fixation scanpaths. At inference, the predicted phase $\mathbb{1}[p_t\ge0.5]$ is appended
to the history, and generation stops after the first fixation with
$\tau_t>0.5$ or after seven fixations, the same maximum length as for
all baselines. The termination head ends $99.4\%$ of the test
scanpaths itself at the seventh fixation; only $0.6\%$ reach the
length limit. Similarly ChestSearch, HAT, OAT and SCoPE predict termination, while Gazeformer and MedGaze decode a fixed
number of seven fixations.

% \subsection{Phase-aware coverage supervision.}
% The coverage loss discourages redundant same-phase
% fixations using broader neighborhoods for search than confirmation,
% motivated by coarse-to-fine visual
% search~\cite{over2007coarse}. Let $V_t^{z_t}$ denote the
% soft mask around previous same-phase fixations, excluding
% the annotated next-fixation neighborhood. We measure
% overlap through
% \begin{equation}
%     R(Q,V)=
%     \frac{\sum_u Q(u)V(u)}
%          {\sum_u Q(u)+\epsilon},
% \end{equation}
% and apply it to the corresponding specialized head and
% fused prediction:
% \begin{equation}
%     \mathcal{L}_{\mathrm{cov}}
%     =
%     \mathbb{E}_{t}
%     \left[
%         \beta_{z_t}R(Q_t^{z_t},V_t^{z_t})
%         +\gamma R(Q_t^{\mathrm{fix}},V_t^{z_t})
%     \right].
% \end{equation}
% Here, $Q_t^{0}=Q_t^{s}$ and $Q_t^{1}=Q_t^{c}$.
% We use a weaker confirmatory penalty
% ($\beta_1<\beta_0$) to accommodate localized revisits.

\subsection{Phase-Aware Coverage Supervision}
The coverage loss discourages redundant same-phase fixations
using broader neighborhoods for search than confirmation,
motivated by coarse-to-fine visual search~\cite{over2007coarse}.
Let $V_t^{z_t}$ denote the soft mask around previous same-phase
fixations (Gaussians with 33\,px for search and 16\,px for
confirmation), excluding the annotated next-fixation
neighborhood (8\,px). We measure overlap through
\begin{equation}
    R(Q,V)=
    \frac{\sum_u Q(u)V(u)}
         {\sum_u Q(u)+\epsilon},
\end{equation}
and apply it to the corresponding specialized head and
fused prediction:
\begin{equation}
    \mathcal{L}_{\mathrm{cov}}
    =
    \mathbb{E}_{t\in\mathcal{T}_{\mathrm{fix}}}
    \left[
        \beta_{z_t}R(Q_t^{z_t},V_t^{z_t})
        +\gamma R(Q_t^{\mathrm{fix}},V_t^{z_t})
    \right],
\end{equation}
where $Q_t^{0}=Q_t^{s}$ and $Q_t^{1}=Q_t^{c}$. We use
$\beta_0=1$, $\gamma=0.5$, and a weaker confirmatory penalty
$\beta_1=0.3$ to accommodate localized revisits. At inference, the next fixation is the maximum of $P_t$ after excluding
locations within 16\,px of previously predicted fixations.

\subsection{Duration Supervision}
Smooth-$L_1$ loss supervises the predicted fixation duration
in seconds:
\begin{equation}
    \mathcal{L}_{\mathrm{dur}}
    =
    \mathbb{E}_{t\in\mathcal{T}_{\mathrm{fix}}}
    [\operatorname{SmoothL1}(\widetilde{d}_t,d_t)],
\end{equation}
where $\widetilde{d}_t$ is sampled from the predicted duration
distribution during training, following
ChestSearch~\cite{pham2025gazesearch}.

\subsection{Combined Objective}
The combined objective is
\begin{equation}
\begin{aligned}
    \mathcal{L} ={}&
    \mathcal{L}_{\mathrm{fix}}
    +\lambda_s\mathcal{L}_{s}
    +\lambda_c\mathcal{L}_{c}
    +\lambda_{\mathrm{phase}}\mathcal{L}_{\mathrm{phase}}\\     
    &+\lambda_{\mathrm{cov}}\mathcal{L}_{\mathrm{cov}}
    +\lambda_{\mathrm{dur}}\mathcal{L}_{\mathrm{dur}}          
    +\lambda_{\mathrm{stop}}\mathcal{L}_{\mathrm{stop}}.
\end{aligned}
\end{equation}
The loss weights account for differences in scale across the
supervision terms, with the fused fixation loss serving as the
unit-weight reference. The three fixation losses share the same
dense focal formulation and thus a common scale. We set
$\lambda_s=\lambda_c=0.5$, so that the two specialized heads
together receive the same weight as the fused prediction.       
The remaining terms are per-sample losses of comparable
magnitude: binary cross-entropy for phase and termination,
Smooth-$L_1$ on durations in seconds, and overlap ratios in
$[0,1]$ for coverage. We weight them uniformly with
$\lambda_{\mathrm{phase}}=\lambda_{\mathrm{cov}}
=\lambda_{\mathrm{dur}}=\lambda_{\mathrm{stop}}=0.5$.
We optimize the fixation encoder--decoder, learned embeddings,   
prediction heads, and the prior weight $\alpha$ (main paper         
Eq.~(4)), while keeping the image feature extractor and
MedGrounder frozen.

\section{Training Configuration and Ablations}
\label{sec:supp_training_ablations}
We provide optimization details and additional experiments
examining visual-history pooling (\cref{sec:supp_history_pooling}), phase embeddings (\cref{sec:supp_history_pooling}), spatial
fusion (\cref{sec:fusion}), and individual model components (\cref{sec:ablation}), as well as
performance variability across training seeds~(\cref{sec:Robustness}).

\subsection{Optimization and Hyperparameters}
We initialize SCoPE from the released ChestSearch
checkpoint~\cite{pham2025gazesearch} and train for 20,000
steps using AdamW with an initial learning rate of $10^{-5}$
and weight decay of $10^{-4}$. We use a batch size of 24
and dropout of 0.1. The learning rate is reduced by a factor
of 0.1 at epochs 12 and 20. We keep these optimization settings
fixed across SCoPE ablations. We evaluate checkpoints every
1,000 steps and select the checkpoint with the highest Overall score on the EGG validation set.
Unless stated otherwise, Overall denotes the duration-aware
score used for checkpoint selection. It sums ScanMatch with
and without duration, all five individual MultiMatch components
(shape, direction, length, position, and duration;
\Cref{tab:supp_multimatch_components}), STDE, and ERR.
We subtract $0.1\,\mathrm{SED}$ to account for its opposite
direction and larger numerical scale. The duration-free
variant omits duration-aware ScanMatch and the MultiMatch
duration component. For the baselines, we follow the training settings of their
published implementations, with model-specific adaptations
described in the experimental setup (Sec.~5.1).  

\begin{table}[h]
\centering
\scriptsize
\caption{\textbf{MultiMatch components on EGG.}
Same checkpoints and test records as the main comparison.
Means reportet in Table~2 use four spatial components or all five with duration.
Best values are bold; second-best are underlined, ranked before rounding.}
\label{tab:supp_multimatch_components}
\setlength{\tabcolsep}{2pt}
\renewcommand{\arraystretch}{1.12}
\resizebox{\columnwidth}{!}{%
\begin{tabular}{lccccc|cc}
\toprule
\multirow{2}{*}{Method}
& \multicolumn{5}{c}{Components $\uparrow$}
& \multicolumn{2}{c}{Mean $\uparrow$} \\
\cmidrule(lr){2-6}\cmidrule(lr){7-8}
& Shape & Dir. & Len. & Pos. & Dur. & w/o Dur. & w/ Dur. \\
\midrule
OAT & 0.920 & 0.662 & 0.904 & 0.803 & -- & 0.822 & -- \\
HAT & 0.914 & 0.648 & 0.902 & 0.807 & -- & 0.818 & -- \\
GazeFormer & 0.932 & 0.664 & 0.914 & 0.838 & \underline{0.690} & 0.837 & 0.808 \\
MedGaze & \textbf{0.933} & \underline{0.675} & 0.920 & \underline{0.846} & 0.680 & \underline{0.843} & \underline{0.811} \\
ChestSearch & \underline{0.932} & 0.655 & \textbf{0.925} & 0.819 & 0.646 & 0.833 & 0.796 \\
\midrule
SCoPE & 0.931 & \textbf{0.675} & \underline{0.924} & \textbf{0.847} & \textbf{0.705} & \textbf{0.844} & \textbf{0.817} \\
\bottomrule
\end{tabular}%
}
\end{table}

\subsection{Visual-History Pooling and Phase Embeddings}
\label{sec:supp_history_pooling}
We vary the search-history pooling neighborhood to examine
how its spatial extent affects fixation prediction.
\Cref{tab:supp_pooling_validation} compares $3\times3$,
$5\times5$, and $7\times7$ search pooling while retaining
local $1\times1$ confirmation features and learned phase
embeddings. Pooling has stride one and preserves the feature-grid
resolution and token dimensions. Results vary across metrics:
$3\times3$ achieves the highest ERR, while $5\times5$ yields
the lowest SED. The $7\times7$ configuration achieves the
highest ScanMatch, MultiMatch, and STDE scores, as well as
the highest Overall score, supporting its use in the main experiments.

\begin{table}[h]
\centering
\small
\caption{\textbf{Effect of search-history pooling size.}
Validation results with $1\times1$ confirmation pooling.
SM, MM, and Overall include duration.
Best values are bold, ranked before rounding.}
\label{tab:supp_pooling_validation}
\setlength{\tabcolsep}{3pt}
\renewcommand{\arraystretch}{1.12}
\resizebox{\columnwidth}{!}{%
\begin{tabular}{c|cccccc}
\toprule
Search pooling
& SM $\uparrow$
& MM $\uparrow$
& SED $\downarrow$
& STDE $\uparrow$
& ERR $\uparrow$
& Overall $\uparrow$ \\
\midrule
$3\times3$
& 0.341 & 0.815 & 5.489 & 0.829
& \textbf{0.860} & 5.946 \\
$5\times5$
& 0.345 & 0.816 & \textbf{5.422} & 0.831
& 0.852 & 5.961 \\
$7\times7$
& \textbf{0.350} & \textbf{0.819} & 5.493
& \textbf{0.831} & 0.850 & \textbf{5.972} \\
\bottomrule
\end{tabular}%
}
\end{table}

\noindent At $7\times7$ pooling, we additionally compare learned and
fixed phase embeddings to test whether adapting their representation
during training helps beyond providing fixed phase identifiers.
The fixed vectors use the same initialization but remain frozen
during training. Learned embeddings yield higher validation
Overall (5.972 versus 5.953), supporting joint optimization
of the phase representation and fixation predictor.

\subsection{Contrastive Suppression in Spatial Fusion}
\label{sec:fusion}
We examine the phase-weighted spatial fusion defined in Sec.~3.3, where the confirmation probability
$p_t$ weights the search and confirmatory maps,
$\sigma(S_t)$ and $\sigma(C_t)$, to produce $P_t$.
We test whether suppressing shared spatial responses before
this fusion improves fixation prediction. Specifically, we
subtract a scaled version of each map from the other, clip
negative values to zero, and combine the resulting maps using
the same phase weights. The suppression strength $\lambda=0$
recovers SCoPE's standard fusion.

\begin{table}[h]
\centering
\small
\caption{\textbf{Effect of contrastive suppression.}
Validation results for contrastive suppression in phase-weighted
spatial fusion. $\lambda=0$ disables suppression and corresponds
to SCoPE's standard fusion.}
\label{tab:supp_contrastive_fusion}
\setlength{\tabcolsep}{3pt}
\renewcommand{\arraystretch}{1.12}
\resizebox{\columnwidth}{!}{%
\begin{tabular}{c|cccccc}
\toprule
$\lambda$
& SM $\uparrow$
& MM $\uparrow$
& SED $\downarrow$
& STDE $\uparrow$
& ERR $\uparrow$
& Overall $\uparrow$ \\
\midrule
$0$
& \textbf{0.350} & \textbf{0.819} & 5.493
& \textbf{0.831} & \textbf{0.850} & \textbf{5.972} \\
$0.25$
& 0.345 & 0.816 & \textbf{5.459}
& 0.828 & 0.833 & 5.937 \\
$0.50$
& 0.337 & 0.812 & 5.487
& 0.823 & 0.816 & 5.870 \\
$0.75$
& 0.334 & 0.813 & 5.534
& 0.816 & 0.820 & 5.858 \\
$1.00$
& 0.314 & 0.809 & 5.649
& 0.807 & 0.772 & 5.731 \\
\bottomrule
\end{tabular}%
}
\end{table}

\noindent  \Cref{tab:supp_contrastive_fusion} shows that suppression reduces
validation Overall, ScanMatch, MultiMatch, STDE, and ERR at every
tested nonzero strength, although mild suppression improves SED.
These results suggest that overlap between the heads can provide
useful spatial information and support retaining their contributions
without explicit cross-phase suppression.

\subsection{Leave-One-Component-Out Ablation}
\label{sec:ablation}
To complement the progressive ablation in the main paper,
we remove one component at a time from full SCoPE while
retaining the others (\Cref{tab:supp_component_removal}).
Disabling \textit{Split} replaces the specialized spatial
heads with a shared head; disabling \textit{History} removes
phase-dependent feature pooling while retaining fixation
history. Full SCoPE achieves the highest Overall, ScanMatch,
and MultiMatch scores and the lowest SED. Removing the
evidence prior produces the largest Overall reduction,
from $5.949$ to $5.822$. Replacing the specialized heads
with a shared head reduces Overall to $5.895$, despite
retaining the prior. Individual metrics reveal trade-offs:
the shared head yields higher STDE, while removing phase
embeddings increases ERR. In the progressive ablation,
phase-conditioned history alone provides only a small
Overall improvement, whereas adding phase embeddings
alongside it yields a larger gain. This suggests that these two components complement each other: history pooling controls
the spatial extent of visual features, while phase embeddings
explicitly encode their viewing phase for the fixation encoder decoder.

\begin{table}[h]
\centering
\small
\caption{\textbf{Leave-one-component-out ablation on EGG.}
Test results with validation-selected checkpoints, as in Table~4 of the main paper. Each subsequent row removes
one component from full SCoPE.}
\label{tab:supp_component_removal}
\setlength{\tabcolsep}{3pt}
\renewcommand{\arraystretch}{1.12}
\resizebox{\columnwidth}{!}{%
\begin{tabular}{cccc|cccccc}
\toprule
Split & Prior & History & Phase
& SM $\uparrow$
& MM $\uparrow$
& SED $\downarrow$
& STDE $\uparrow$
& ERR $\uparrow$
& Overall $\uparrow$ \\
\midrule

\ablYes & \ablYes & \ablYes & \ablYes
& \textbf{0.340} & \textbf{0.817} & \textbf{5.476}
& \underline{0.830} & \underline{0.854} & \textbf{5.949} \\

\midrule

\ablNo & \ablYes & \ablYes & \ablYes
& \underline{0.337} & 0.812 & \underline{5.536}
& \textbf{0.832} & 0.835 & 5.895 \\

\ablYes & \ablNo & \ablYes & \ablYes
& 0.320 & 0.809 & 5.602
& 0.816 & 0.834 & 5.822 \\

\ablYes & \ablYes & \ablNo & \ablYes
& 0.334 & \underline{0.814} & 5.565
& 0.826 & 0.848 & \underline{5.902} \\

\ablYes & \ablYes & \ablYes & \ablNo
& 0.334 & 0.810 & 5.579
& 0.829 & \textbf{0.860} & 5.900 \\

\bottomrule
\end{tabular}%
}
\end{table}

\noindent\textbf{Evidence prior without phase modeling.} Removing
the evidence prior causes the largest drop in the ablation~\cref{tab:supp_component_removal}. We
therefore test how much of SCoPE's improvement is due to the added
grounding. For this, we add the same frozen MedGrounder prior with
laterality adjustment to ChestSearch~\cite{pham2025gazesearch},
keeping its single fixation head and omitting phase-dependent
history and phase embeddings. The prior raises Overall from
$5.684$ to $5.788$ (SM $0.296 \rightarrow 0.321$, MM
$0.796 \rightarrow 0.802$, SED $5.633 \rightarrow 5.563$, STDE
$0.811 \rightarrow 0.829$), which is less than half of SCoPE's
improvement to $5.949$. ERR, however, stays at $0.805$, while
SCoPE reaches $0.854$ with the same prior. This is unexpected, since the prior directly highlights evidence regions and should mainly improve ERR. To
understand this, we measure how much each model relies on the
prior by setting it to zero at inference, which is equivalent to
setting its learned weight $\alpha$ in Eq.~(4) to zero, while
keeping all other weights unchanged. ERR drops for both models (single head: $0.743$; SCoPE: $0.811$), so both
use the prior. However even without the prior, SCoPE matches the
single head variant with the prior. In the single-head variant, the prior is added at every step, although it is only relevant for confirmatory
fixations, so the head must implicitly learn when to follow it and when not.
SCoPE instead applies the prior only in its confirmatory head and
weights this head by the predicted phase (Eq.~(5)). We hypothesize
that this specialization also lets the confirmatory head learn
typical evidence locations from image features alone, which would
explain why SCoPE retains high ERR without the prior. This is
consistent with the lower ERR of the single-head SCoPE variant in
\Cref{tab:supp_component_removal}. SCoPE's gains thus come mainly
from combining the grounding with explicit modeling of search and
confirmation.

\begin{table*}[t]
\centering
\small
\caption{\textbf{Scanpath prediction across training seeds.}
To assess training variability, we report mean $\pm$
standard deviation across three training seeds on all
689 EGG test records. Best means are bold; second-best are underlined,
ranked before rounding.}
\label{tab:supp_scanpath_multiseed}
\setlength{\tabcolsep}{2pt}
\renewcommand{\arraystretch}{1.15}

\begin{tabular*}{\textwidth}{@{\extracolsep{\fill}}l*{9}{c}@{}}
\toprule
\multirow{2}{*}{Method}
& \multicolumn{2}{c}{ScanMatch $\uparrow$}
& \multicolumn{2}{c}{MultiMatch $\uparrow$}
& \multirow{2}{*}{SED $\downarrow$}
& \multirow{2}{*}{STDE $\uparrow$}
& \multirow{2}{*}{ERR $\uparrow$}
& \multicolumn{2}{c}{Overall $\uparrow$} \\
\cmidrule(lr){2-3}
\cmidrule(lr){4-5}
\cmidrule(lr){9-10}
& w/o Dur. & w/ Dur.
& w/o Dur. & w/ Dur.
& & & & w/o Dur. & w/ Dur. \\
\midrule

OAT
& \mstd{.302}{.005}
& --
& \mstd{.824}{.002}
& --
& \mstd{6.022}{.026}
& \mstd{.794}{.004}
& \mstd{.666}{.026}
& \mstd{4.457}{.042}
& -- \\

HAT
& \mstd{.301}{.019}
& --
& \mstd{.819}{.005}
& --
& \mstd{5.999}{.120}
& \mstd{.791}{.008}
& \mstd{.684}{.031}
& \mstd{4.454}{.072}
& -- \\

GazeFormer
& \mstd{.336}{.005}
& \mstd{.284}{.003}
& \mstd{.840}{.003}
& \mstd[\underline]{.810}{.002}
& \mstd{5.649}{.072}
& \mstd{.825}{.003}
& \mstd{.666}{.006}
& \mstd{4.622}{.020}
& \mstd{5.595}{.019} \\

MedGaze
& \mstd{.354}{.005}
& \mstd[\underline]{.306}{.003}
& \mstd[\underline]{.841}{.003}
& \mstd{.810}{.001}
& \mstd[\underline]{5.623}{.031}
& \mstd[\underline]{.827}{.001}
& \mstd{.741}{.021}
& \mstd{4.725}{.021}
& \mstd[\underline]{5.715}{.020} \\

ChestSearch
& \mstd[\underline]{.359}{.004}
& \mstd{.303}{.004}
& \mstd{.834}{.001}
& \mstd{.798}{.001}
& \mstd{5.636}{.052}
& \mstd{.814}{.002}
& \mstd[\underline]{.804}{.006}
& \mstd[\underline]{4.748}{.018}
& \mstd{5.706}{.027} \\

\midrule
SCoPE
& \mstd[\mathbf]{.384}{.004}
& \mstd[\mathbf]{.336}{.004}
& \mstd[\mathbf]{.843}{.003}
& \mstd[\mathbf]{.814}{.003}
& \mstd[\mathbf]{5.515}{.037}
& \mstd[\mathbf]{.827}{.003}
& \mstd[\mathbf]{.856}{.003}
& \mstd[\mathbf]{4.886}{.017}
& \mstd[\mathbf]{5.921}{.026} \\

\bottomrule
\end{tabular*}
\end{table*}

\subsection{Robustness Across Training Runs}
\label{sec:Robustness}
To assess sensitivity to training randomness, we repeat training
across three independent runs and report mean $\pm$ standard deviation in \Cref{tab:supp_scanpath_multiseed}.
The results follow the main paper's findings: SCoPE outperforms
the competing predictors on ScanMatch, MultiMatch, SED, ERR,
and Overall, while STDE is comparable to MedGaze. These results support the robustness
of SCoPE's performance across training runs.

% #------------------------------------------------------------------------------------------------------------------------------------------------

\begin{table*}[t]
\centering
\small
\caption{\textbf{Paired downstream differences.}
SCoPE gains with 95\% paired patient-cluster bootstrap CIs
(10,000 resamples). Units are percentage points, except FHR
(ranks saved); positive values favor SCoPE. Bold indicates statistically significant differences
(95\% CI excludes zero).}
\label{tab:supp_downstream_paired_main_checkpoint}
\setlength{\tabcolsep}{2pt}
\renewcommand{\arraystretch}{1.15}
\resizebox{\textwidth}{!}{%
\begin{tabular}{@{}l*{8}{c}@{}}
\toprule
& \multicolumn{2}{c}{EGMA / CheXpert} & \multicolumn{3}{c}{Localization / EGG} & \multicolumn{3}{c}{XGLASS / ReXGroundingCT} \\
\cmidrule(lr){2-3}\cmidrule(lr){4-6}\cmidrule(lr){7-9}
Comparator & $\Delta$Acc. & $\Delta$Macro F1 & $\Delta$IoU & $\Delta$PG & $\Delta$AUROC & $\Delta$Hit@10 & $\Delta$AR@10 & $\Delta$FHR \\
\midrule
\begin{tabular}[c]{@{}l@{}}Sent.-aligned gaze\end{tabular}
& \gci{+0.60}{-0.30}{1.50}
& \gci{+0.64}{-0.29}{1.60}
& \gci[\mathbf]{+8.97}{7.43}{10.48}
& \gci[\mathbf]{+9.23}{3.23}{14.80}
& \gci[\mathbf]{+7.74}{2.85}{12.88}
& \gci[\mathbf]{+6.62}{1.35}{12.23}
& \gci{-0.34}{-1.65}{1.01}
& \gci{+1.31}{-0.88}{3.50} \\

MedGrounder
& \gci{+1.10}{-0.20}{2.41}
& \gci[\mathbf]{+1.72}{0.30}{3.20}
& \gci[\mathbf]{+14.34}{12.46}{16.11}
& \gci[\mathbf]{+17.71}{11.27}{24.28}
& \gci[\mathbf]{+5.75}{1.19}{10.65}
& \gci{+2.79}{-2.12}{7.96}
& \gci{-0.21}{-1.36}{0.95}
& \gci[\mathbf]{+2.24}{0.80}{3.74} \\

GazeFormer
& \gci{+1.00}{-0.30}{2.31}
& \gci{+0.88}{-0.45}{2.27}
& \gci[\mathbf]{+3.80}{2.17}{5.26}
& \gci[\mathbf]{+10.00}{4.73}{15.38}
& \gci[\mathbf]{+5.70}{1.00}{10.10}
& \gci{+4.88}{-1.71}{11.62}
& \gci{-0.94}{-2.97}{0.97}
& \gci[\mathbf]{+3.15}{0.55}{5.85} \\

MedGaze
& \gci{+0.60}{-0.60}{1.90}
& \gci{+0.74}{-0.57}{2.11}
& \gci[\mathbf]{+7.40}{6.10}{8.73}
& \gci[\mathbf]{+11.45}{6.04}{16.90}
& \gci[\mathbf]{+9.66}{5.16}{14.01}
& \gci{+5.23}{-1.41}{11.89}
& \gci{-0.91}{-2.59}{0.76}
& \gci[\mathbf]{+5.98}{2.83}{9.22} \\

ChestSearch
& \gci{+0.60}{-0.70}{1.92}
& \gci{+0.38}{-0.96}{1.78}
& \gci[\mathbf]{+7.51}{6.46}{8.61}
& \gci{+4.06}{-0.94}{9.23}
& \gci{+2.82}{-0.79}{6.24}
& \gci[\mathbf]{+12.20}{5.69}{18.88}
& \gci{-0.12}{-1.94}{1.68}
& \gci[\mathbf]{+6.05}{3.70}{8.54} \\

\bottomrule
\end{tabular}%
}
\end{table*}

\section{Downstream Evaluation Details}
\label{sec:sup_downstream_datasets}

This section supplements the downstream experiments in the
main paper with evaluation splits (\cref{sec:splits}) and guidance-selection details (\cref{sec:rendering}).

\subsection{Evaluation Splits}
\label{sec:splits}
\noindent\textbf{EGMA~\cite{ma2024eye}.}
We train on 1,032 EGD radiographs and select guidance
configurations on a separate CheXpert $5{\times}200$
validation cohort. Final zero-shot classification uses the
released GLoRIA CheXpert $5{\times}200$ test cohort.
The validation and test cohorts are patient-disjoint.

\noindent\textbf{Abnormality localization~\cite{bigolin2023localization}.}
We use 877 EGD images for training and 155 for validation.
The test subset contains 164 finding-level records from
65 held-out EGG patients, evaluated against their matched
REFLACX abnormality ellipses.

\noindent\textbf{XGLASS~\cite{glockler2026xglass}.}
We retain the original ReXGroundingCT~\cite{baharoon2026rexgroundingct} splits:
2,181 training, 271 validation, and 287 test CT--finding
cases. The test set contains 204 patients.
The same patient-disjoint splits are used for every
guidance source.

% \subsection{Guidance Rendering and Selection}

% We select rendering configurations separately for each
% guidance source and task using validation data only.
% EGMA selection uses accuracy, with macro F1 breaking ties;
% localization uses AUROC, and XGLASS uses Hit@10.
% The selected configurations remain fixed for test evaluation.

% \noindent\textbf{Radiologist gaze and competing predictors.}
% \Cref{tab:downstream_baseline_sweep} reports the Gaussian
% bandwidth sweep for sentence-aligned radiologist gaze and
% predictions from GazeFormer, MedGaze, and ChestSearch.
% For radiologist guidance in XGLASS, we retain the original
% released importance maps without Gaussian rendering.

% \noindent\textbf{Our predicted gaze.}
% \Cref{tab:downstream_ours} compares shared
% Gaussian widths, phase-specific widths with equal peak
% amplitudes, and phase-specific widths with reduced search
% amplitudes. Here, $\sigma_S/\sigma_C$ denotes the
% search/confirmation widths, and $a_S/a_C$ their relative
% peak amplitudes. Selection considers all configurations
% jointly for each task. The selected settings use
% $\sigma_S/\sigma_C=2/8$ for EGMA and localization and
% $2/10$ for XGLASS, with $a_S/a_C=0.25$ throughout.

\subsection{Guidance Rendering and Selection}
\label{sec:rendering}
For every guidance source and task, we select the rendering
configuration on validation data only and keep it fixed for test
evaluation. EGMA selects by accuracy with macro F1 breaking ties,
localization by AUROC, and XGLASS by Hit@10 with the lower first-hit rank (FHR)
breaking ties.

\noindent\textbf{Baselines.} Fixations predicted by GazeFormer,
MedGaze, and ChestSearch and sentence-aligned radiologist fixations are rendered with a shared Gaussian width
$\sigma\in\{6,8,10\}$\,px, centered on one degree of visual angle,
which corresponds to about $8$\,px in the REFLACX viewing setting
at our $224$\,px resolution (\Cref{tab:downstream_baseline_sweep}).
For XGLASS, radiologist guidance uses the original released
importance maps. MedGrounder already predicts dense evidence maps
rather than individual fixations, so it requires no additional Gaussian
rendering and is used directly.

\noindent\textbf{SCoPE.} Since SCoPE labels each fixation as search
or confirmation, we can additionally render the two phases
differently (\Cref{tab:downstream_ours}). Besides the three shared
widths used for the baselines, we test narrow search Gaussians with
broader confirmatory Gaussians ($\sigma_S/\sigma_C$), with equal or
reduced search amplitude ($a_S/a_C$). All nine configurations are
compared jointly per task. The selected settings use
$\sigma_S/\sigma_C=2/8$ for EGMA and localization and $2/10$ for
XGLASS, with $a_S/a_C=0.25$ throughout, thus emphasizing
confirmatory fixations over exploratory search.

\subsection{Paired CIs for Downstream Differences}
We assess downstream differences using 10,000 paired
patient-cluster bootstrap resamples, applying the same
patient draws to both methods and recomputing each metric.
\Cref{tab:supp_downstream_paired_main_checkpoint} reports
95\% confidence intervals conditional on fixed checkpoints,
without adjustment for multiple comparisons. The strongest evidence comes from localization: SCoPE
improves IoU over radiologist gaze and GazeFormer by
$8.97$ and $3.80$ percentage points, respectively, with
both confidence intervals remaining clearly above zero. The Hit@10 gain over
radiologist gaze also excludes zero, whereas classification
differences against radiologist gaze and competing gaze
predictors remain positive but uncertain.

% \section*{Video Generation Statement}
% The supplementary video was scripted, narrated, and rendered with
% the assistance of Claude (Anthropic); all content and results were
% verified by the authors.

\newpage

\begin{table*}[t]
\centering
\small
\caption{\textbf{Gaussian bandwidth and phase weighting for our gaze.}
Validation scores are percentages.
$\sigma_S/\sigma_C$ denotes search/confirmation Gaussian standard
deviations in pixels; $a_S/a_C$ denotes their relative peak amplitudes.
Bold marks the configuration used for each task.}
\label{tab:downstream_ours}
\setlength{\tabcolsep}{4pt}
\renewcommand{\arraystretch}{1.10}
\begin{tabular*}{\textwidth}{@{\extracolsep{\fill}}lcccccc@{}}
\toprule
& & & \multicolumn{2}{c}{EGMA / CheXpert}
& Localization & XGLASS / CT \\
\cmidrule(lr){4-5}
\cmidrule(lr){6-6}
\cmidrule(lr){7-7}
Guidance
& $\sigma_S/\sigma_C$ (px)
& $a_S/a_C$
& Val. Acc. $\uparrow$
& Val. Macro F1 $\uparrow$
& Val. AUROC $\uparrow$
& Val. Hit@10 $\uparrow$ \\
\midrule
\multirow{3}{*}{\shortstack[l]{Ours\\(shared width)}}
& 6/6   & 1 & 55.40 & 54.60 & 76.23 & 58.67 \\
& 8/8   & 1 & 55.40 & 54.63 & 74.78 & 58.67 \\
& 10/10 & 1 & 55.50 & 54.71 & 77.26 & 54.24 \\
\midrule

\multirow{3}{*}{\shortstack[l]{Ours\\(phase-specific widths)}}
& 2/6  & 1 & 55.30 & 54.54 & 76.83 & 59.04 \\
& 2/8  & 1 & 55.50 & 54.72 & 74.69 & 57.93 \\
& 2/10 & 1 & 55.30 & 54.55 & 74.25 & 59.02 \\
\midrule

\multirow{3}{*}{\shortstack[l]{Ours\\(phase-specific widths\\ and amplitudes)}}
& 2/6  & 0.25 & 55.20 & 54.46 & 74.70 & 57.20 \\
& 2/8  & 0.25 & \textbf{55.60} & \textbf{54.81}
& \textbf{77.61} & 57.93 \\
& 2/10 & 0.25 & 55.60 & 54.80
& 74.01 & \textbf{59.04} \\
\bottomrule
\end{tabular*}
\end{table*}

\begin{table*}[t]
\centering
\small
\caption{\textbf{Gaussian bandwidth selection for baseline guidance.}
Validation scores are percentages. Bold marks the selected
configuration for each guidance source and task.
EGMA selects by accuracy, with macro F1 breaking ties;
localization uses AUROC, and XGLASS uses Hit@10.}
\label{tab:downstream_baseline_sweep}
\setlength{\tabcolsep}{4pt}
\renewcommand{\arraystretch}{1.10}
\begin{tabular*}{\textwidth}{@{\extracolsep{\fill}}lccccc@{}}
\toprule
& & \multicolumn{2}{c}{EGMA / CheXpert}
& Localization & XGLASS / CT \\
\cmidrule(lr){3-4}
\cmidrule(lr){5-5}
\cmidrule(lr){6-6}
Guidance & $\sigma$ (px)
& Val. Acc. $\uparrow$ & Val. Macro F1 $\uparrow$
& Val. AUROC $\uparrow$ & Val. Hit@10 $\uparrow$ \\
\midrule
\multirow{3}{*}{Sentence-aligned gaze}
& 6  & 55.10 & 54.41 & 75.68 & -- \\
& 8  & 55.00 & 54.21 & 74.86 & \textbf{56.46}$^{\dagger}$ \\
& 10 & \textbf{55.60} & \textbf{54.77}
& \textbf{75.89} & -- \\
\midrule
\multirow{3}{*}{GazeFormer}
& 6  & \textbf{55.70} & \textbf{54.97}
& 73.04 & \textbf{53.51} \\
& 8  & 55.40 & 54.48 & \textbf{76.63} & 52.77 \\
& 10 & 55.30 & 54.52 & 72.90 & 51.29 \\
\midrule
\multirow{3}{*}{MedGaze}
& 6  & \textbf{55.90} & \textbf{55.07}
& \textbf{74.07} & 49.08 \\
& 8  & 55.70 & 54.79 & 71.32 & \textbf{49.82} \\
& 10 & 55.40 & 54.50 & 73.96 & 47.60 \\
\midrule
\multirow{3}{*}{ChestSearch}
& 6  & \textbf{55.80} & \textbf{55.02}  & \textbf{74.55} & \textbf{51.66} \\
& 8  & 55.70 & 54.93
& 73.76 & 47.60 \\
& 10 & 55.30 & 54.58 & 72.78 & 51.66 \\
\bottomrule
\end{tabular*}

\vspace{2pt}
\parbox{\textwidth}{\footnotesize
$^{\dagger}$ XGLASS uses the original released radiologist gaze maps;
the entry does not represent selection of a Gaussian width.}
\end{table*}

\end{document}